\documentclass[twoside,12pt]{article}

\usepackage{PRIMEarxiv}

\usepackage[utf8]{inputenc} 
\usepackage[T1]{fontenc}    
\usepackage[colorlinks=true, linkcolor=blue, citecolor=blue, urlcolor=blue]{hyperref}

\usepackage{url}            
\usepackage{booktabs}       
\usepackage{amsfonts}       
\usepackage{nicefrac}       
\usepackage{microtype}      
\usepackage{lipsum}
\usepackage{fancyhdr}       
\usepackage{graphicx}       
\graphicspath{{media/}}     

\usepackage{graphicx}%
\usepackage{multirow}%
\usepackage{amsmath,amssymb,amsfonts}%
\usepackage{amsthm}%
\usepackage{mathrsfs}%
\usepackage[title]{appendix}%
\usepackage{xcolor}%
\usepackage{textcomp}%
\usepackage{manyfoot}%
\usepackage{booktabs}%
\usepackage{algorithm}%
\usepackage{algorithmicx}%
\usepackage{algpseudocode}%
\usepackage{listings}%
\usepackage{easyReview}
\theoremstyle{thmstyleone}%
\theoremstyle{thmstyletwo}%
\theoremstyle{thmstylethree}%
\usepackage{caption}
\title{Decoding Face Verification Decisions: A Locally Interpretable Boosted Features Approach in Video Archive Documentation
}

\author{
  Martin Winter \\
   Institute for Digital Technologies \\
   JOANNEUM RESEARCH Forschungsgesellschaft mbH,
   Graz, Austria \\
   \texttt{martin.winter@joanneum.at} \\
   \AND
  Helmut Neuschmied \\
   Institute for Digital Technologies \\
   JOANNEUM RESEARCH Forschungsgesellschaft mbH,
   Graz, Austria \\
  \texttt{helmut.neuschmied@joanneum.at} \\
  \And
 Werner Bailer \\
  Institute for Digital Technologies \\
  JOANNEUM RESEARCH Forschungsgesellschaft mbH,
  Graz, Austria  \\
 \texttt{werner.bailer@joanneum.at} \\
}

\begin{document}
\maketitle

\begin{abstract}
{
	Film and video archives hold vast collections of historically relevant content, and the (co-)appearance of specific persons is often one of the most interesting properties. However, while archive documentation often only provides a list of persons on item level, it is often desired to have more detailed metadata, describing which person is depicted in the content (and if so, where).
	So in this extended version of our conference paper from CBMI 2023~\cite{MW_Neuschmied2023ExplainableFaceVerification} we obtain a set of sample images from web searches based on person names mentioned in the documentation, perform a face verification task using an AI-based method to determine whether (and where) a person appears in the content and furthermore analyse the influence of different proposed process conditions and types of errors in automated face sample retrieval on the end-to-end performance of the face verification process. 
	In an additional step we propose to give the user deeper insights into the success or failure of the entire verification process and thus we apply our recently published explanation method for face verification from EUVIP 2022~\cite{Winter:9922905} to study how the explainability quality performance changes when applying it to completely different dataset. Furthermore, in addition to the work in~\cite{Winter:9922905} in this extended version we also analyse the generalization capabilities of the explainability approach when transferring it between different databases, analyse and enhance the results, and study the contributions regarding different parts of the face for positive and negative verifications. Finally we show several explanation examples and present an improved visualization method for the explanations obtained.
}
\end{abstract}


\section*{Preamble}
This paper is an extended version of our previously published work~\cite{Winter:9922905} and~\cite{MW_Neuschmied2023ExplainableFaceVerification}. It builds upon the original publications by providing additional background, further analysis, and expanded discussion of the results. For details regarding general contribution and novelties of the extended paper see sections~\ref{sec1} and \ref{ssec:ContributionAndNovelties}.

\pagebreak

\section{Introduction}\label{sec1}

Film and video archives hold vast collections of historically relevant content. The co-appearance of specific individuals is often one of the most interesting properties, as legacy audiovisual documentation is typically at the level of a data carrier (e.g. film can or tape).
In many cases, a list of individuals related to a complete content item is available, i.e. individuals who are depicted or who contribute to the creation of the content. However, the exact location of individuals within the video is often missing from the documentation, which can make it difficult to retrieve clips or video segments relevant to specific persons of interest~\cite{MW_Neuschmied2023ExplainableFaceVerification}.

In the base paper~\cite{MW_Neuschmied2023ExplainableFaceVerification} for this extended version publication, we already have demonstrated the principle feasibility to cope with that challenges by using an approach where we collected face templates of individuals (particularly those of public interest) from the web using search engines such as Google Images, Bing Image Search and DuckDuckGo, and found images of people matching certain criteria, such as a particular name or job title. In the lack of a complete persons' database, we treat identifying individuals as a face verification task, whereby a person's face in an image or video is compared to one or more template images to determine whether they are the same person. This process also provides the temporal location in the video, enabling the relevant segment to be retrieved in response to a query. 
Nevertheless this type of application carries the risk of both the face verification step failing and the samples collected in response to a text query containing images of different people. 

In consequence it is thus also crucial to understand why a person could be verified correctly or incorrectly. 
Therefore, in this extended version of the paper published in CBMI 2023~\cite{MW_Neuschmied2023ExplainableFaceVerification} we build also on our recently published explainable face verification method from EUVIP 2022~\cite{Winter:9922905}, where the main idea was the combination of a state of the art face recognition algorithm with an explanation model, that generates interpretable and transparent explanations of the entire verification decision. So we can get deeper insights into the decision-making process of the face verification method and the explainability approach can help to improve transparency, accountability, and fairness in the use of face recognition technology.
The main step further - compared to the basic work showing principal feasibility of "Locally Interpretable Boosted Features" (LIBF) for face verification tasks~\cite{Winter:9922905} - is the extension of the investigation of the proposed embedding's generalization capabilities to the more complex IJB-C dataset~\cite{Maze2018_IarpaJanusBenchmarkCFaceDatasetAndProtocol}. 
Moreover, we also investigate in detail the contribution of individual face parts in unsupervised embedding training, and present novel and additional content, and experiments than shown in~\cite{Winter:9922905} by performing single face verification using key-frames from the YouTube Faces (YTF) datasets, thus taking into account a more complex and a better established dataset. %
Finally, as another substantial extension to the use-case specific application work in~\cite{MW_Neuschmied2023ExplainableFaceVerification} we also perform a statistical analysis of the face-parts contributions for positive or negative high confidence verifications and show more comprehensive explanations based on an improved visualization method.

\subsection{Extended paper's contribution summary and relation to the original work}
\label{ssec:ContributionAndNovelties}

\noindent Summarizing, this article addresses the following contributions:
\begin{itemize}%
	\item We construct a dataset based on Youtube Faces~\cite{Wolf:5995566} to mimic the challenges in a face verification task in video, when only person names are available on entire program level.
	\item We propose a fully automatic pipeline including face sample retrieval and face verification based on ArcFace~\cite{deng2019arcface}. 
	\item We analyse the influence of different proposed process conditions and types of errors in automated face sample retrieval on the end-to-end performance of the face verification process.
	\item We apply the recently proposed explainable face verification method, and study its performance when applied outside in the real-world setting. 
\end{itemize}
\noindent Building on our previous work published in~\cite{MW_Neuschmied2023ExplainableFaceVerification} and~\cite{Winter:9922905}, this extended paper provides the following novel, additional contributions:
\begin{itemize}%
	\item We investigate how the explainability performs when the embedding training is trained on a completely different dataset.
	\item We investigate the contribution of individual face-parts in the unsupervised embedding training in detail.
	\item We evaluate the single-face verification performance of the approach on YouTube Faces databases' key frames.
	\item We present a detailed statistical analysis of face-parts contributions for the verification task.
	\item We present an extensive set of explanations with an improved visualization method.
\end{itemize}

\noindent To the best of our knowledge, the entire work is the first scientific paper to study in detail the impact of sample data quality on the pipeline and to introduce explainability to the mentioned task.

The rest of this paper is organized as follows: Section~\ref{sec:related} describes related work, and Section~\ref{sec:process}
outlines the proposed process for Video-Archive-Documentation, discusses its challenges and presents the implemented workflow.  
Section~\ref{sec:xfv_method} describes the applied explainable face verification method used, and the adaptations made for the specific use case. 
The dataset and evaluation protocols for Video-Archive-Documentation are then described in the Section~\ref{sec:eval}.
Section~\ref{sec:Exp_Res_Explainability} contains all the experiments and results on explainability. In particular the description of the datasets and measures used, all the experiments conducted and also the proper communication of explanations to the end user are covered in this section.  
Section~\ref{sec:conclusion} concludes the paper.

\section{Related Work}
\label{sec:related}

In this section we review related work regarding the most relevant areas for the proposed explanation method applied to the video archive use-case, in particular on the use of face recognition and verification for video archive documentations and explainable AI methods in their application to face analysis. In addition we give background information to the Explainable Boosting Machine (EBM), a specific method used in our proposed explanation approach as base classifier.

\subsection{Face Analysis and application to Video Archive Documentation}
Like in other research fields, the scientific community shifted to using deep learning based algorithms for face recognition during the last years. Most state of the art approaches extract multiple and powerful face features from the input data (usually an image) to allow for a high qualitative and distinctive representation used in a subsequent recognition process to significantly improve the robustness and performance. The most important examples commonly used in literature are e.g.\ FaceNet~\cite{MW_Schroff2015_FaceNet} and ArcFace~\cite{MW_Deng2019_Arcface}. It is also worth mentioning the MagFace-approach~\cite{MW_Meng2021_MagfaceAUniversalRepresentationForFaceRecognitionAndQualityAssessment} which is in principle just an extension of ArcFace.

While there is a wealth of literature on different types of face analysis tasks, few of those address the issue of also mining samples to enable video archive documentation. A notably exception is the usage of face recognition to index historical television recordings of the DRA~\cite{DRA:DeutschesRundfunkarchivDRA}, the archive maintaining the legacy of the broadcast production of the former German Democratic Republic~\cite{muehling:2017}. While the authors start from a few samples from the dataset, they report crawling additional samples from the Internet (though apparently not in an automated fashion as proposed in our method). 
Another example is the work of Brown et al.~\cite{brown:2021} who propose an automatic method for labelling faces in video. In particular they distinguish between famous and non-famous people, based on the number of results returned by image search. In addition, they use active speaker detection to complement facial identification. 
Other work from M\"uller-Budack et al.~\cite{muller:2018} proposes a method based on crawling samples from Google image search for mining person relations from archived news video content. 
Nevertheless the closest work to ours is the recent work of Lisena et al.~\cite{lisena:2021,lisena:2022}, who propose a system for face recognition in historic television content. They use an automated crawler based on Google image search to obtain the samples, and remove outliers automatically based on FaceNet features~\cite{schroff:2015} or by a human user in the loop. However, they work with a training step for a list of persons of interest in order to perform identification later, while we aim to perform verification based on legacy metadata on programme granularity.

\subsection{Explainability Methods for Face-Analysis tasks}
Explainable AI is a very active field of research, and a number of methods have been successfully applied to face analysis tasks. 
One of the earlier examples is Layer-wise Relevance Propagation (LRP)~\cite{bach2015pixel}, a framework that decomposes the prediction of a deep neural network for a sample image into relevance scores for image regions. It helps to interpret highly complex deep neural networks by back-propagating the predictions. LRP has been successfully applied to explainable facial expression recognition e.g. in~\cite{arbabzadah:2016}. 
SHapley Additive exPlanations (SHAP)~\cite{MW_Lundberg2017_UnifiedApproachInterpretingModelPredictions} are a framework for method interpretability that provides data features and importance values for specific predictions. It focuses on quantifying the positive or negative influence of a feature (or a particular dimension of a multidimensional feature) on the classifier's decision. The approach is related to Shapley-values, which refer in game theory to the average of all the marginal contributions to all possible coalitions. This average is used as a baseline and SHAP shows the impact of each feature by interpreting and measuring the relative impact of a given value against this baseline.
Another type of generic explainability methods focuses on providing visual feedback in the image space. One of the earlier approaches is producing saliency map visualisations through deconvolutional networks~\cite{zeiler:2014}. Other methods worth mentioning are Class Activation Maps (CAMs)~\cite{zhou:2016} indicating the discriminative regions of an image used by a CNN to determine the class of the image or Grad-CAM++~\cite{chattopadhay:2018} which are an extension of the Grad-CAM method providing improved visual explanations of CNN model predictions.
While all previously mentioned methods required deep inside into the model's architecture and implementation, so called ``black box'' techniques are model agnostic and provide explanations without knowing internal structure of the classifier. One of the most important interpretability techniques to study the decision process inside an algorithm by capturing feature interactions is LIME (Local Interpretable Model-Agnostic Explanations)~\cite{MW_Ribeiro2016_WhyShouldTrust}, which in particular analyses the relation between the input data and the prediction in a perturbation-based forward propagation manner. Thus it can be used on any model acting as a surrogate model. In principle LIME modifies a test data instance by altering its input values (slightly) and observes the impact on the output.
Another prominent example working on black-box models is Randomised Input Sampling for Explanation~\cite{petsiukRiseRandomizedInput2018} - RISE. This algorithm is able to generate a saliency map for any black-box model, indicating how important each pixel of the image is with respect to the network's decision. 

Although many explanatory approaches have been naively applied to face recognition 	(e.g., LIME and RISE have been applied to face recognition in ~\cite{mery:2022}, class activation maps and saliency maps in ~\cite{castanon:2018, ito:2021}, respectively), their applicability is limited because the elements they use for explanation (e.g., maps highlighting arbitrary regions in the image or combinations of feature dimensions) are not or only partially interpretable by humans. 
This issue has received only limited attention in the literature with the notable exception of Williford et al.~\cite{williford:2020} where the authors tried to find explanation approaches for face recognition that make use of semantically more meaningful features of the face. In particular, they proposed a framework that generates saliency maps based on maximising the match between a probe image and a matching face image, but simultaneously minimising the match between the probe image and a face image in which the region around a facial landmark has been in-painted to replace the original content. In any case, this approach makes it difficult to summarise an explanation in a compact way.

\subsection{Explainable Boosting Machine }
\label{sec:EBM}
As we employ the Explainable Boosting Machine as a state-of-the-art explainable classifier for our proposed approach in this work, we present a short review on this technique in the following. 
The Explainable Boosting Machine (EBM) is a glass-box model, designed to have comparable accuracy to state-of-the-art machine learning methods like Random Forest or XGBoost~\cite{chen:2016} while being highly intelligible and explainable~\cite{MW_noriInterpretmlUnifiedFramework2019}. EBMs are very similar to generalised additive models~\cite{hastie:1987}, but exhibit a number of important improvements besides their ability to uncover the feature contributions to the prediction of a model. The basic idea behind the approach is the selection of a simple additive model. EBMs learn the feature functions $f$ by using modern machine learning techniques such as bagging and gradient boosting. The boosting procedure is carefully restricted to train one feature at a time in a round-robin fashion using a very low learning rate so that feature order does not matter. Cycling also enables the estimation of the feature’s contribution to the final prediction. The main advantage of EBMs in contrast to other approaches for explainability is their capability to discover not only importances for individual feature-dimensions, but also for multiple-feature correlations. To the best of our knowledge, EBM's have not been applied to face recognition before the work in~\cite{Winter:9922905}.

\section{Method description}
\label{sec11}

\subsection{Proposed Process for Video Archive Documentation (using state-of-the art Face Verification)}
\label{sec:process}

\noindent
The proposed process involves the following steps:
\begin{itemize}
	\item \emph{Data collection:} A dataset of face images from annotated persons are collected by querying a web search engine.
	\item \emph{Preprocessing:} The collected face images are preprocessed to extract relevant features, such as facial landmarks or texture. %
	\item \emph{Template creation:} A template is created for a person to be verified by selecting a subset of the preprocessed face images that are representative of their appearance. This template is used as a reference during the verification process.
	\item \emph{Face detection:} In every video, each (or each $k^\mathrm{th}$) frame  is analyzed to detect and extract the face regions.
	\item \emph{Feature extraction:} For each detected face in the video, relevant features are extracted using the same methods as in the preprocessing step of the template face regions.
	\item \emph{Face comparison:} The extracted features from the video are compared with the template data for the persons to be verified. If the similarity between two of them is above a certain threshold, the person is considered verified.
	\item \emph{Output:} The result of the verification process is summarized to obtain the annotation information for which video segments the annotated persons could be verified.
\end{itemize}

\subsubsection{Challenges}

There are several potential challenges and limitations associated with using face image templates obtained from the web for face recognition and verification purposes. The image result set requires preprocessing and cleaning in order to identify outliers (i.e., images of a wrong person) and to remove duplicates.

Images obtained from the web can vary widely in quality, resolution, and lighting conditions, and may include artefacts such as compression effects, watermarks, or other visual impairments. This can make it difficult to obtain accurate and representative face templates for all individuals of interest. 

Collecting and using personal information from the web can raise privacy and ethical concerns, such as issues related to consent, intellectual property rights, and the use of personal information for commercial purposes. Researchers and practitioners working in this area need to be aware of these issues and adhere to ethical guidelines and best practices when collecting and using face image templates from the web. An explainable face verification method allows users to understand how the system works and how decisions are made, which can increase transparency and accountability.

The face verification process needs to compare face regions one-to-one, as we do not exactly know which of the samples represent the intended person. This is more error-prone than comparing one region with many other known faces, as the uniqueness of the mapping gives an indication of the correctness of the recognition. 

\subsubsection{Implemented Workflow}

To recognize the annotated persons in videos, we need sample face pictures of them. The collection of these images should be done automatically by a web search engine. We use DuckDuckGo for obtaining search results for the relevant persons. Three search queries are generated from a name of the individual: \textit{``surname first-name''}, \textit{``first-name surname''} and \textit{surname first-name}. In the latter case, the words do not have to be in the order given and do not have to be consecutive. For each query at maximum 10 images will be downloaded. Each of them has to be different from the previous downloaded ones and only those will be used where one or several face regions are detected by the face detection algorithm. Other experimentally determined constraints are the minimum image width and height (240 pixels), the minimum width (60 pixels) and height (80 pixels) of the face regions and the maximum total number of extracted face regions (17). Face features will be calculated from all retained face detections. Face regions from images where multiple face regions have been detected are only used if no face region from an image containing a single face can be verified in the associated annotated video. This is to support cases where the person can only be found on group photos but no individual photos (which may be the case in a historic context).

For the extraction of the face regions in the template images and in the videos the RetinaFace algorithm~\cite{serengil2020lightface} has been applied. From the face regions, the facial features are calculated on the one hand by the ArcFace algorithm~\cite{deng2019arcface} and on the other hand by our approach for explainable face verification (see Section~\ref{sec:xfv_method}). The verification is done by comparing the face features from each face region in the video with the template data of a person. A match for a video face region is achieved if the similarity with one of the template face regions is above a specified threshold value.

Once the template face images of a person have been used for verification it will be checked which of them has the most matches with the video face regions. This face region and all other face data of this person, which also match this region, will be marked as verified. This provides us with annotation information on these images, which will be used to create filtered collections of test images for various types of evaluations (see also Section~\ref{sec:eval}).

\subsection{Explainable Face Verification}
\label{sec:xfv_method}

\begin{figure}[htp]
	\centering
	\includegraphics[width=\linewidth]{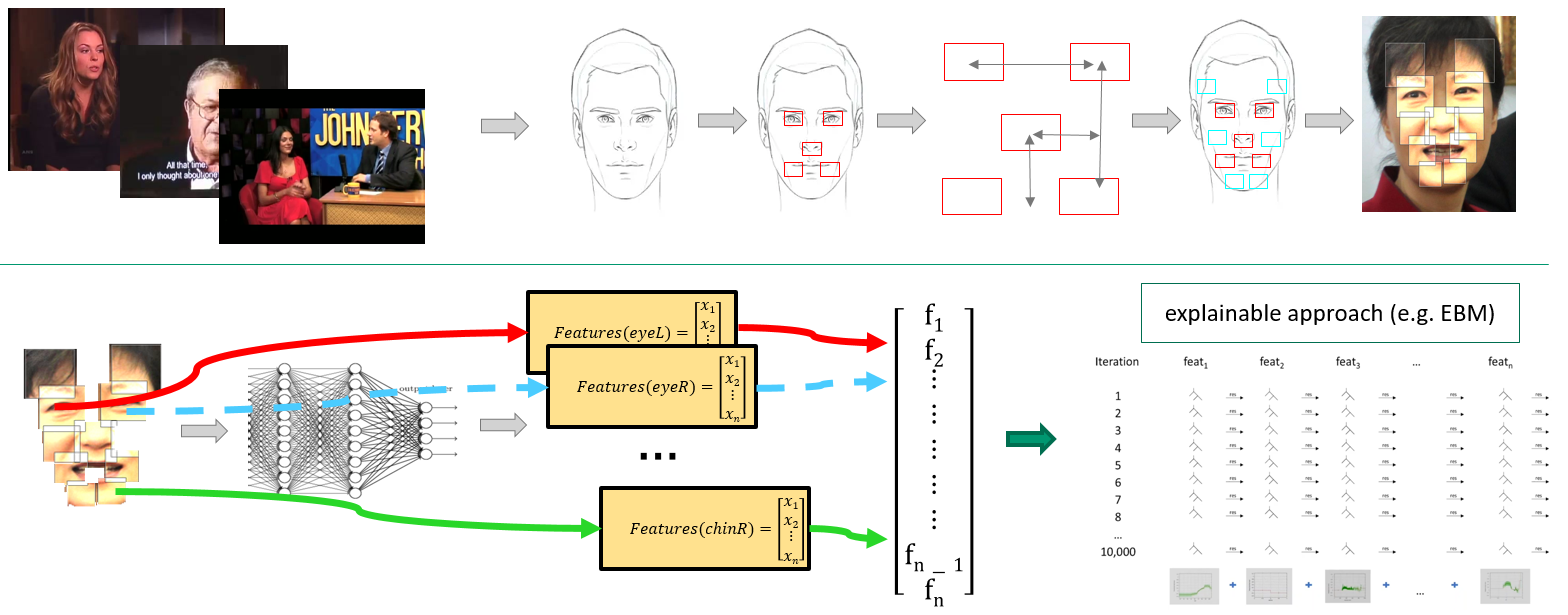}
	\caption{{
			Principle of the LIBF approach for video archive documentation. Local, interpretable features, calculated on regions around distinctive points (anchor points) in the face (thus meaningful and understandable for humans) are used to train an inherently explainable approach -- namely the explainable boosting machine (EBM) - and used for explanation.}}
	\label{fig:LIBFPrinciple2}
\end{figure}

In order to allow for explainability of the decisions made by the face verification system in our proposed workflow, we propose to use human understandable face region descriptors around local, interpretable (meaningful) and distinctive face image patches. In our previous work in~\cite{Winter:9922905} we introduced them as Locally Interpretable Boosted Features (LIBF). For our specific scenario we extract those features from the faces in the video and combine them with the recently proposed explainable boosting machine~\cite{nori2019interpretml} to obtain meaningful explanations. Figure~\ref{fig:LIBFPrinciple2} provides an overview and sketch about the overall approach.

The upper part of Figure~\ref{fig:LIBFPrinciple2} depicts schematically the extraction of the cut out and normalized face as well as its anchor-points (red boxes on eyes, nose and corners of the mouth) from the video key-frames (centre and left section of the figure respectively). Based on their relative positions in order to be scale, rotation and sheer invariant, several other selected and significant patches relative to them are extracted (blue rectangles, right section of the figure). 

The lower part of the figure depicts the extraction of patch-specific features, which might be hand-crafted but local, such as blurriness levels or colour histograms. Nevertheless, more promising is to use specialized local features which we can learn via a self-supervised technique (indicated by the neural network sketch in the left section). 
The right section of the lower part shows the combination of the extracted features exhibiting a local, spatial relationship to the originating positions in the video's face images with an inherently explainable approach (e.g. decision tree or the explainable boosting machine mentioned~\cite{MW_noriInterpretmlUnifiedFramework2019}) which provides a meaningful, locally related explanation of the decisions obtained. 
As a side note we want to mention, that the features might also be used as direct input for a fully-connected neural network or a simple thresholding method using a simple cosine similarity distance in a nearest-neighbour classification setup. Nevertheless, this provides only partial explainability and will also show limited performance in contrast to specialized, non-explainable approaches such as ArcFace~\cite{MW_Deng2019_Arcface} or MagFace~\cite{MW_Meng2021_MagfaceAUniversalRepresentationForFaceRecognitionAndQualityAssessment}. But when using this features trained in parallel to the reference pipeline, similar recognition results allow for an partial explanation of the decisions made by the native pipeline. 

It is also worth noting that while this approach is similar to black-box end-to-end approaches such as RISE~\cite{petsiukRiseRandomizedInput2018}, the main difference is that our approach does not work on original input data (face images), but on (semi-)local face and image features that can be easily interpreted by humans. Furthermore, our approach does not require the generation of variations of the input image, which shows clear advantages in terms of complexity and runtime performance.

\subsubsection{Locally Interpretable Boosted Features (LIBFs)}
\label{sec:LIBF}
Locally Interpretable Boosted Features (LIBFs) are face features calculated on the input data of the face verification pipeline used (face images crawled from the web and extracted from the archive videos). As already discussed and depicted in Figure~\ref{fig:LIBFPrinciple2} they are obtained by calculating patch-specific features using projecting the local image data to an face-specific embedding learned by a self-supervised technique (\hyperref[sec:SelfSupervisedEmbedding]{see paragraph below for details}). 
The rationale behind this specific calculation of features is given by the need for obtaining meaningful explanations on the decisions of the face recognition system in our video archive documentation scenario. Therefore we need to overcome two major drawbacks of common state-the-art face verification methods. 

The first one is related to the high complexity of classification layers in state-of-the-art, non-explainable deep-learning based face recognition approaches. In fact the complex structure prohibits a direct traceability and understanding of decisions taken by a system. Although there exist techniques to substitute the final classification layers by (inherently) understandable approaches (such as e.g. decision trees), there is a significant loss in classification accuracy remaining in that case.

The second drawback is caused by the highly non-linear operations performed during calculation of deep-learning based face-recognition features. Although it is possible to establish relations between certain input pixels of the input image and the individual dimensions of the features obtained for classification (by e.g. LIME), there is no guarantee for their spatial proximity and more important, human interpretability. 

To overcome both issues, we propose to combine the aspects of locally interpreting the input data of the face recognition pipeline with the help of the patch face positions (spatial relations) and the corresponding, high-quality neural network features learned for each patch in an unsupervised manner.

\paragraph{Heuristic selection of meaningful patch locations for feature extraction
}
\label{sec:HeuristicSelectionPatchLocations}

For human understandability of face recognition processes it is crucial to relate explanations to distinctive regions in the face which can easily be identified and interpreted by humans. In our approach we select the five natural anchor points eyes, nose and corners of the mouth as base patches. They can be detected by e.g. the algorithm of Bulat et al.~\cite{bulat2017far} or similar methods for facial landmark detection. 

\begin{figure}[htbp]
	\centerline{
		\includegraphics[width=0.22\textwidth]{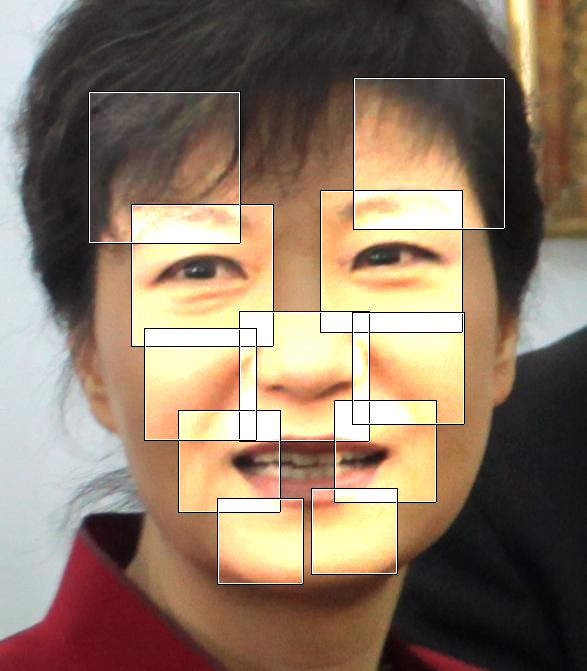} \\
		\includegraphics[width=0.22\textwidth]{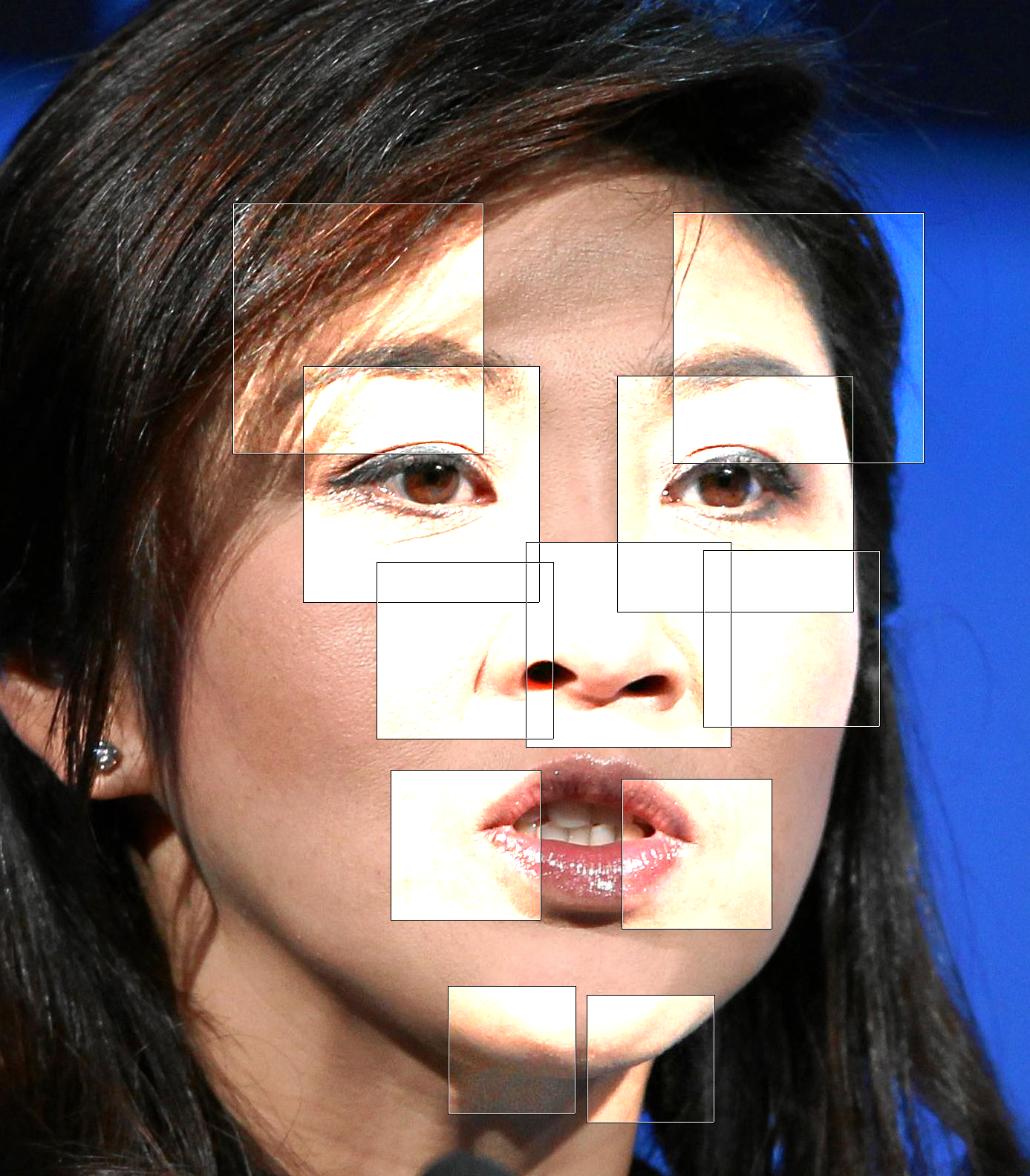} \\
		\includegraphics[width=0.22\textwidth]{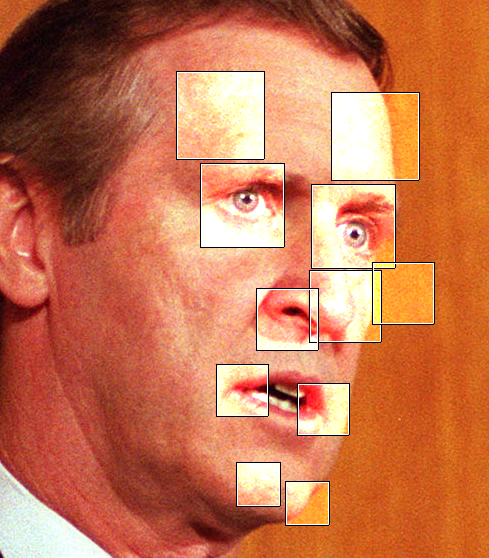} \\
		\includegraphics[width=0.22\textwidth]{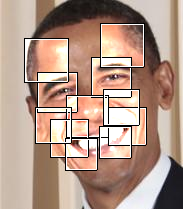}}
	\caption{Examples for meaningful patches extracted by heuristic procedure.}
	\label{fig:PatchLocations}
\end{figure}

In order to capture other potentially important parts of the face, we heuristically selected six additional patches: forehead, cheek and chin (left and right each). The position and size of the additional patches are determined based on the position of the base patches (such as distance between left eye -- right eye or mouth -- nose) to be independent of resolution, scale and rotation of the face. Hence in total 11 patches are extracted from a face image. Figure~\ref{fig:PatchLocations} shows some examples of extracted face patches.

Nevertheless, in the case of extreme rotation around the vertical axis (i.e. side views) some of the patches extracted could be located outside the face or are even invisible. Thus we added a simple heuristic to identify such patches, and store the binary information for the selection of patches to use for the training of the self-supervised patch embedding (we do simply not use such face-images) and the verification feature representation as additional dimension.

\paragraph{Self-supervised learning of feasible patch embedding}
\label{sec:SelfSupervisedEmbedding}

The features describing the individual face patches should be highly distinctive but also as compact as possible to allow for easy interpretation and understanding. Thus it is not feasible to use pre-trained image features from other tasks as e.g. object detection. Moreover it is necessary to specifically tune the representation to the nature of the patches themselves and coevally minimise the number of dimension. In order to avoid the need for annotated and labelled data, we propose to use a self-supervised technique for generating such embeddings. 

In particular, we follow the approach of Grill et al.~\cite{Grill2020_BootstrapYourOwn}, where the authors use a two-stream competitive neural network architecture (Siamese network) to learn an optimal embedding using various augmented views of single images. The network iteratively bootstraps the output of two competitive networks that interact and learn from each other. A stop-gradient module avoids the collapsing of the networks to trivial solutions.
The main advantage is that the method achieves state-of-the-art results as proven for e.g.\ the evaluation protocol of ImageNet~\cite{MW_DengImageNetLargescaleHierarchical2009} -- but without using any negative image pairs -- which makes the approach best suited for our purposes.

In our approach we set the dimensionality of the latent-feature vector (the embedding) to $d=16$. This selection is inspired by the fact, that a dimensionality of face features of 10 already enables useful reconstruction~\cite{MW_CelisLearningFacialRecognition2019}. Thus we obtain a 16-dimensional embedding for each of the patch types (e.g. left-mouth corner, chin etc.).

\subsubsection{Required Adaptations for Video Archive Documentation}

In contrast to the base verification approach using LIBF as described in~\cite{Winter:9922905}, our specific scenario needs two adaptations. 
The first adaptation is the selection of a more general dataset for establishing the embeddings of the face patches. We propose to use the NIST IJB-C dataset~\cite{Maze2018_IarpaJanusBenchmarkCFaceDatasetAndProtocol} which increases emphasis on occlusion and diversity of subject occupation and geographic origin with the goal of improving the representation of the global population. Thus we expect better generalization capabilities due to the increased variance. 
Another advantage of using the IJB-C dataset (which is a de facto standard for today's unconstrained face recognition) is that it contains a larger set of subjects (3,506), which we will need for a sufficient generalization performance during EBM training. 

Another important adaptation is caused by the necessity of using a different, single image, 1:1 face verification protocol. This means that each single image of the crawled dataset is compared to each key-frame of the video without aggregating (averaging) features over time or videos in order to form a so called ``template''. Please note that our scenario does not allow us to use the benchmarking procedure like in the IARPA Janus Benchmark evaluations, where such templates are defined averaging per source video provides improved results. So in  particular, we require real single frames from sample to single frames from video verification, and cannot assume to average face descriptors taking into account media provenance information, i.e. the information from which media the face image was taken. In addition we can also get no benefit from tracking faces over time, as we use single-web crawled images in our scenario and no inter-frame correspondence is available.

\begin{figure}[tb]
	\centering
	\includegraphics[height=0.187\textheight]{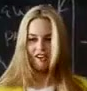} 
	\includegraphics[width=0.144\textheight]{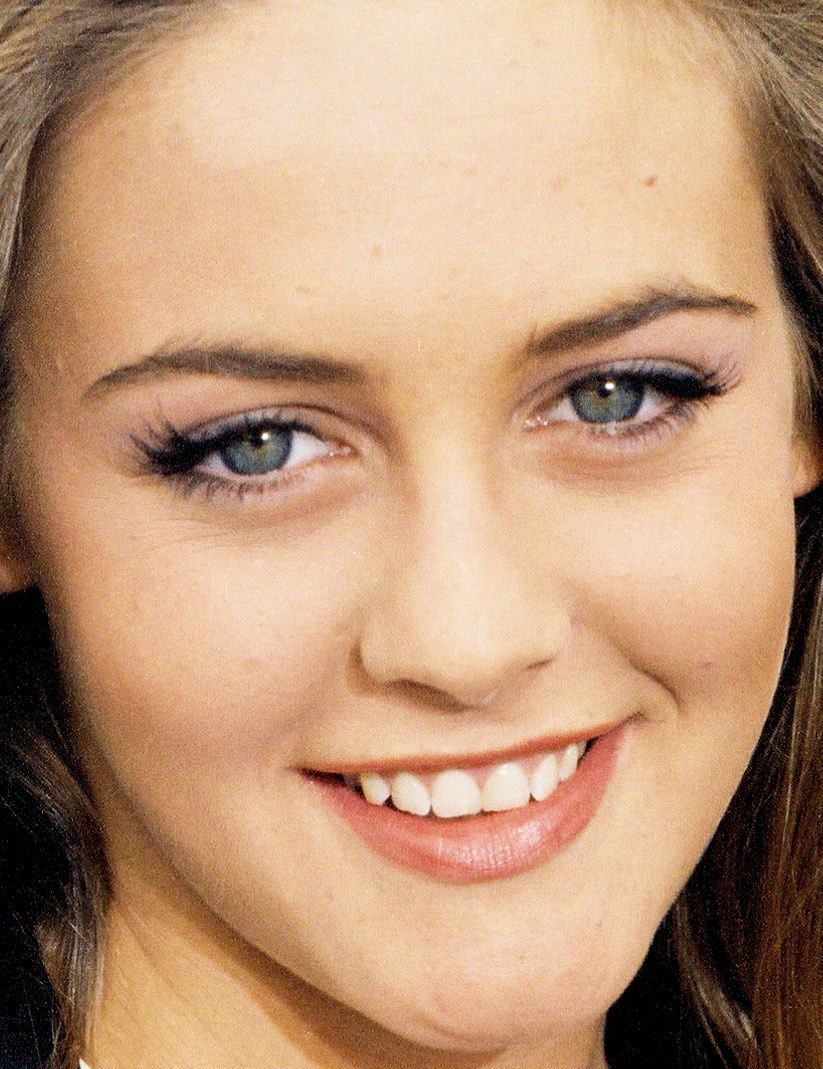} 
	\includegraphics[width=0.160\textheight]{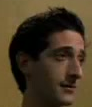} 
	\includegraphics[width=0.169\textheight]{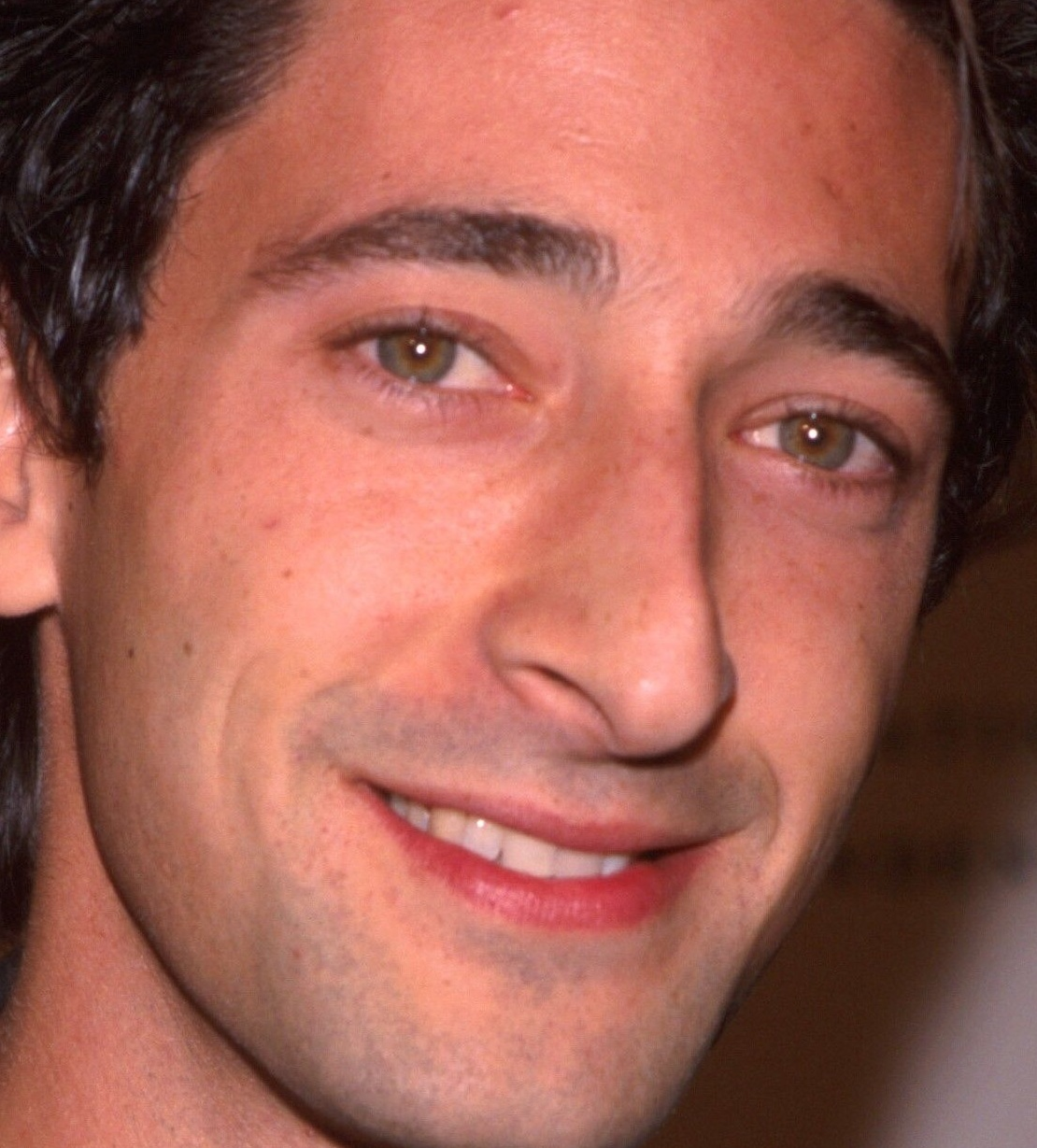}
	\caption{Some face samples with different(left) quality from video. 
	}
	\label{fig:videosamples}
\end{figure}

Finally we want to mention, that web-crawled archive images are usually of much better quality than samples extracted from video. This is caused by compression during encoding, scaling and blurring effects degrading the images and we have to cope with that difficulty in a proper way (see Figure~\ref{fig:videosamples} for some examples).

This aspect is also covered by the IJB-C dataset when selecting matching pairs across all unique persons from several media showing different quality.

\section{Experiments and Results on Verification}
\label{sec:eval}

~ \linebreak

\noindent We evaluated our approach for explainable face verification by comparing the verification results with the ones of the method where the facial features were calculated using the ArcFace algorithm~\cite{deng2019arcface} Different metrics  (e.g. balanced accuracy, precision, recall, F1) 
have been calculated for different dataset variations through combinations of video and person data. Depending on whether more face regions can be verified, or whether in the video appear more unannotated people, the dataset may be more or less balanced in this respect. Therefore the metric balanced accuracy (BA) is used instead of the metric accuracy,
which is calculated by the formula:\[\text{BA} = \frac{1}{2} *  \left(\frac{TP}{TP+FN} + \frac{TN}{TN+FP}\right)\]

\subsection{YouTube Faces Dataset}
\label{ssec:YouTubeFaces}

For the evaluation we used the YouTube Faces Dataset (YTF)~\cite{Wolf:5995566}. The YTF dataset contains 3,425 videos of 1,595 different people. The persons are a subset of the subjects included in the Labeled Faces in the Wild (LFW) dataset~\cite{huang:inria-00321923}. An average of 2.15 videos are available for each subject. The shortest clip duration is 48 frames, the longest clip is 6,070 frames, and the average length of a video clip is 181.3 frames.
In most of the video clips only one annotated person can be seen. To simulate a dataset containing multiple persons in each video, several videos can be concatenated. For this purpose, up to nine other videos were randomly selected for each video in order to be able to set a test parameter, which specifies the minimum number of different persons that occur.

We also want to be able to use the dataset to test what happens if we verify one or more persons, that do not appear in the video. Therefore, it is not only necessary to combine videos, but also to combine face data from different persons. This can be done in two ways: One option is to simply sequentially analyse a video with the face data of several persons. The other option is to simulate that a web search for a person results in a certain number of false face regions from other persons. For this evaluation, individual face data from different, verified persons are mixed together to obtain a defined noise face template set.
To make different data combinations comparable and reproducible, the randomly selected possible combinations of videos and person data\footnote{see \url{https://gitlab.eurecom.fr/xaiface_project/xaiface_public/videoverificationusecase/-/blob/main/video_person_selection.json} for details} were stored in JSON format as follows:

\lstset{texcl=true,basicstyle=\small\sf,commentstyle=\small\rm,mathescape=true,escapeinside={(*}{*)}}
\begin{lstlisting}
	// video key-frame directories
	"Videos": [video_1, video_23, ..., video_1211],
	// person data directories
	"Persons": [Person_1, Person_123, ..., Person_1311]
	...
\end{lstlisting}

For the YTF dataset, the facial regions of the annotated person are available for each video. Depending on the following conditions a detected face region in a video is counted as true positive (TP), false positive (FP), true negative (TN), or false negative (FN) (see Table~\ref{table:eval-cond}):
\begin{itemize}
	\item Region overlap: There is an overlap between the annotated and the detected region in the video image.
	\item Different person: The person template region does not show the annotated person. 
	\item Match result: The face features of the detected region in the video image and of the person template region match with a score which is higher then a defined recognition threshold.
\end{itemize}

\begin{table}[tb]
	\centering
	\begin{tabular}{ p{1.6cm}p{1.6cm}p{1.6cm}p{1.6cm}  }
		\toprule
		Region Overlap&\vtop{\hbox{\strut Different}\hbox{\strut Person}}& 
		\vtop{\hbox{\strut Match}\hbox{\strut Result}}& 
		\vtop{\hbox{\strut Scored}\hbox{\strut Result}}\\
		\midrule
		True   & True  & True  &   FP\\
		True   & True  & False &   FN\\
		True   & False & True  &   TP\\
		True   & False & False &   FN\\
		False  & True  & True  &   FP\\
		False  & True  & False &   TN\\
		False  & False & True  &   FP\\
		False  & False & False &   TN\\
		\bottomrule
	\end{tabular}
	\caption{
		Scored results of the face verification under different detection and face feature match conditions.}
	\label{table:eval-cond}
\end{table}

\subsection{Experiments and Results}
\label{sec:results}

\begin{figure}[tb]
	\centering
	\includegraphics[width=0.9\linewidth]{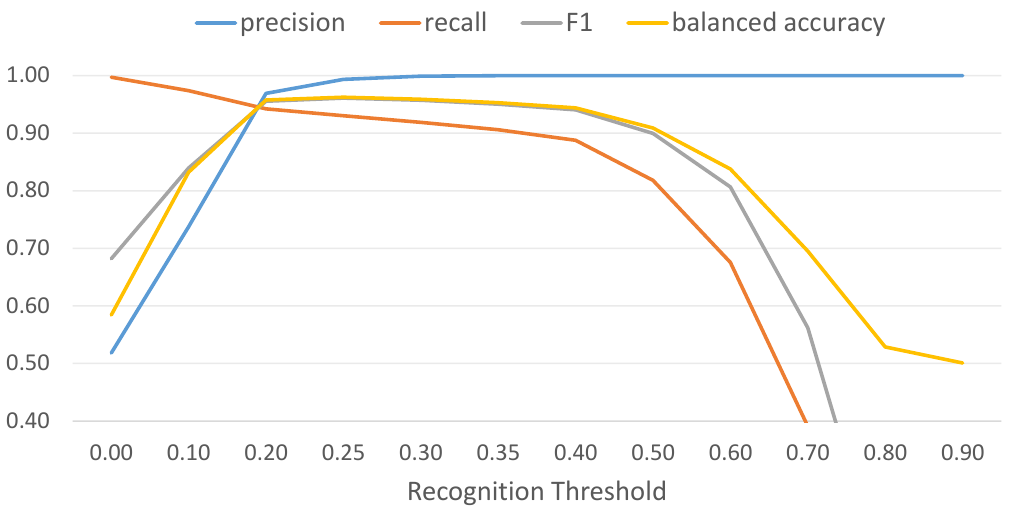}
	\caption{
		Verification result of the ArcFace algorithm for different detection thresholds based on the video dataset with two concatenated videos.}
	\label{fig:rec_thresh}
\end{figure}

The first step of the further evaluation is to determine the matching threshold of the facial feature values using the ArcFace algorithm. To do this, we create a video dataset containing at least two persons by merging two preselected videos. %
and perform an evaluation with these data using different detection thresholds. Since the annotation data is only used for the first video in each case, the detections in the second video are not annotated (will be counted as FP or TN). Therefore, we get a quite balanced dataset. The highest score for balanced accuracy was obtained for the recognition threshold with a value of 0.25 (see Figure~\ref{fig:rec_thresh}). This threshold was used for further evaluations.

\begin{figure}[tb]
	\centering
	\includegraphics[width=0.85\linewidth]{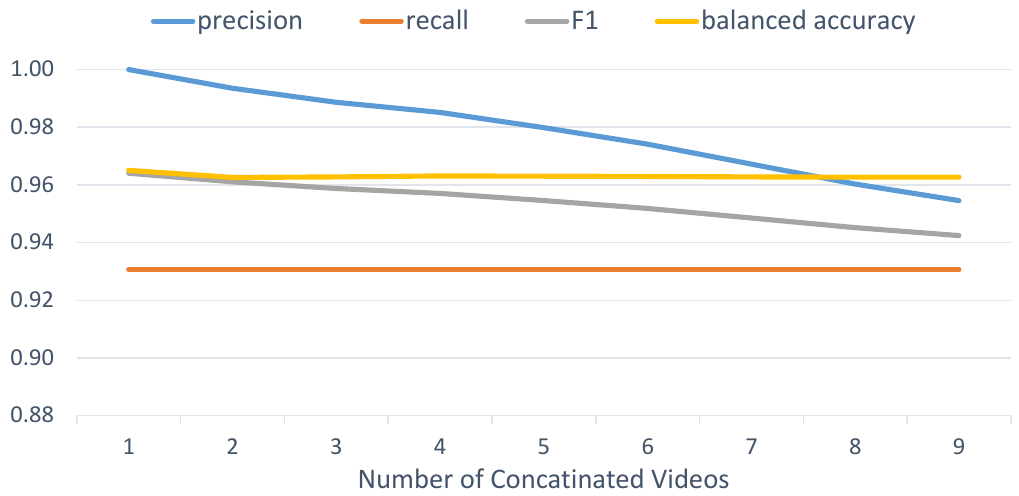}
	\caption{
		Verification result of the ArcFace algorithm for different number of concatenated videos.}
	\label{fig:conc_videos}
\end{figure}

We have measured the impact on the verification process as the number of unannotated persons in the video increases. This was simulated by merging several videos into one, but only using the annotation data from one person appearing in the first video. The result for the ArcFace algorithm can be seen in Figure~\ref{fig:conc_videos}. As the number of facial regions to be compared increases, the false positive rate rises moderately, resulting in a slight decrease in the precision and thus the F1 value.

\begin{figure}[tb]
	\centering
	\includegraphics[width=0.85\linewidth]{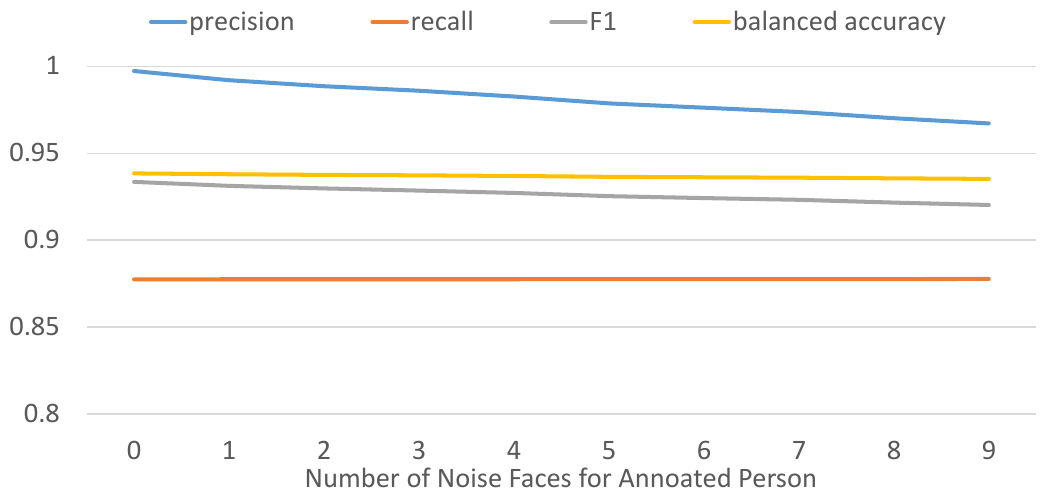}
	\caption{
		Verification result of the ArcFace algorithm for different number of added wrong template face regions for the annotated person. The videos are composed of 5 concatenated videos and the annotated person appears only in one.
	}
	\label{fig:noise_faces}
\end{figure}

How many pictures of a person are found on the internet depends very much on the person's fame, profession, activity on social networks etc. If not many of these pictures can be found, the internet search results will contain many face pictures of other people. The extent to which these wrong template face images have an influence on verification can be seen in Figure~\ref{fig:noise_faces}. For this experiment, only one facial image of the annotated person was used at a time and in addition a different number of individual images of other persons were added to the person template data set.

\begin{figure*}[]
	\centering
	\includegraphics[width=0.40\linewidth]{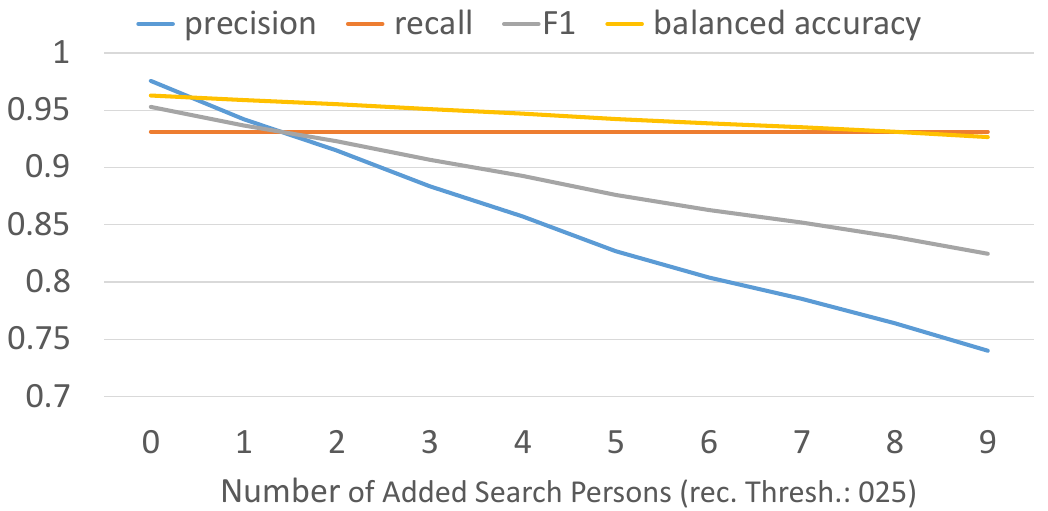}
	\hspace{1cm}
	\includegraphics[width=0.47\linewidth]
	{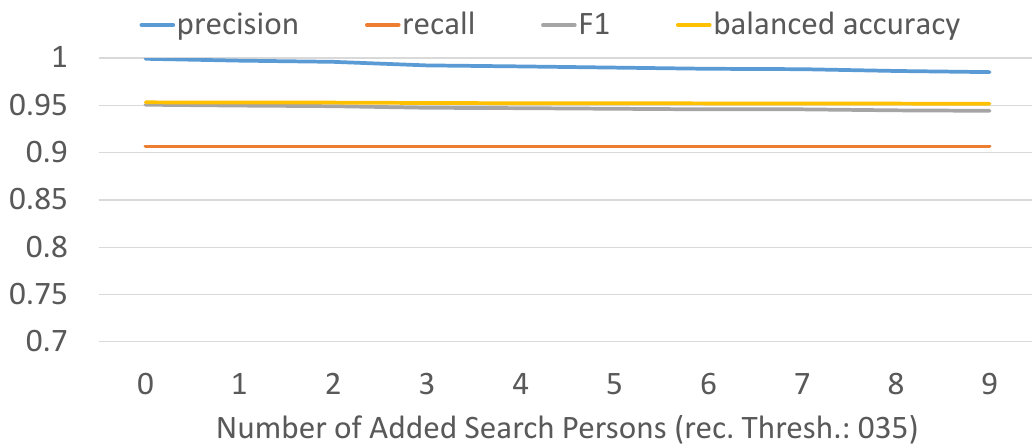}
	\caption{Verification result of the ArcFace algorithm for different number of added
		search persons (recognition threshold 0.25 left and 0.35 right). Videos are composed of five concatenated videos; annotations are only available from one video and person.}
	\label{fig:conc_persons}
\end{figure*}

The number of persons searched for in the videos will also affect the verification results. Therefore, we also test the case where we validate with template sets of different persons. For that we use videos consisting of five concatenated videos where only one of the persons to be verified appears in the video. As can be seen in Figure~\ref{fig:conc_persons} (left), the number of persons searched for has a high impact on verification performance. We have found that we can maintain high precision values if we increase the detection threshold to 0.35 without getting significantly lower recall values (see~Figure~\ref{fig:conc_persons} right).

\section{Experiments and Results on Explainability}
\label{sec:Exp_Res_Explainability}

\subsection{Datasets and Measures for explainability evaluations}
For our base experiments on explainability we used the public available IARPA Janus Benchmark-B (IJB-B) and Benchmark-C (IJB-C) datasets as main image sources as well as the single image and key-frames from the videos in the YouTube Faces Dataset (YTF) already described in~\ref{ssec:YouTubeFaces}.	

The NIST IJB-B dataset was released in 2017 as an extension of the initial IJB-A dataset in order to have a more uniform geographic distribution of subjects across the globe. It consists of 1,845 subjects with human-labelled ground truth (i.e., face bounding boxes, eye/nose/mouth corner locations) and contains 21,798 still images and 55,026 frames from 7,011 videos. 

IJB-C, released in 2018, added 1,661 new subjects to the 1,845 subjects contained in IJB-B to increase emphasis on occlusion and diversity of subject occupation and geographic origin with the goal of improving the representation of the global population. Hence the IJB-C dataset is significantly more challenging than other published datasets, and is a de-facto standard for unconstrained face recognition. Moreover both datasets have been used for evaluation of the reference pipelines ArcFace and MagFace.

For a fair verification for our experiments we selected and implemented the IARPA Janus Benchmark-C face challenge baseline 1:1 Verification protocol~\cite{Maze2018_IarpaJanusBenchmarkCFaceDatasetAndProtocol}, as this is actually one of the most recent and most comprehensive protocols to guarantee consistency of evaluation results between several evaluations.

\subsection{Experiments on embedding performance} 
\label{sec:ExpEmbeddingPerformance}

One prerequisite to enable explainability using EBM and LIBF is the unsupervised calculation of a proper embedding for the face patches. Thus we followed the steps of~\cite{Winter:9922905} and generate all the face image patches on individual locations as described in Section~\ref{sec:HeuristicSelectionPatchLocations}. In the next step we learn a specific embedding according to the procedure described in Section~\ref{sec:SelfSupervisedEmbedding} for each patch type and dataset individually. The learning is conducted for each patch separately and took between 7 and 29 hours (per patch type) depending on the patch type on an Intel Xeon E5-2640 CPU (2.4GHz). 

\begin{figure}[htbp]
	\centering
	\includegraphics[width=0.99\linewidth]{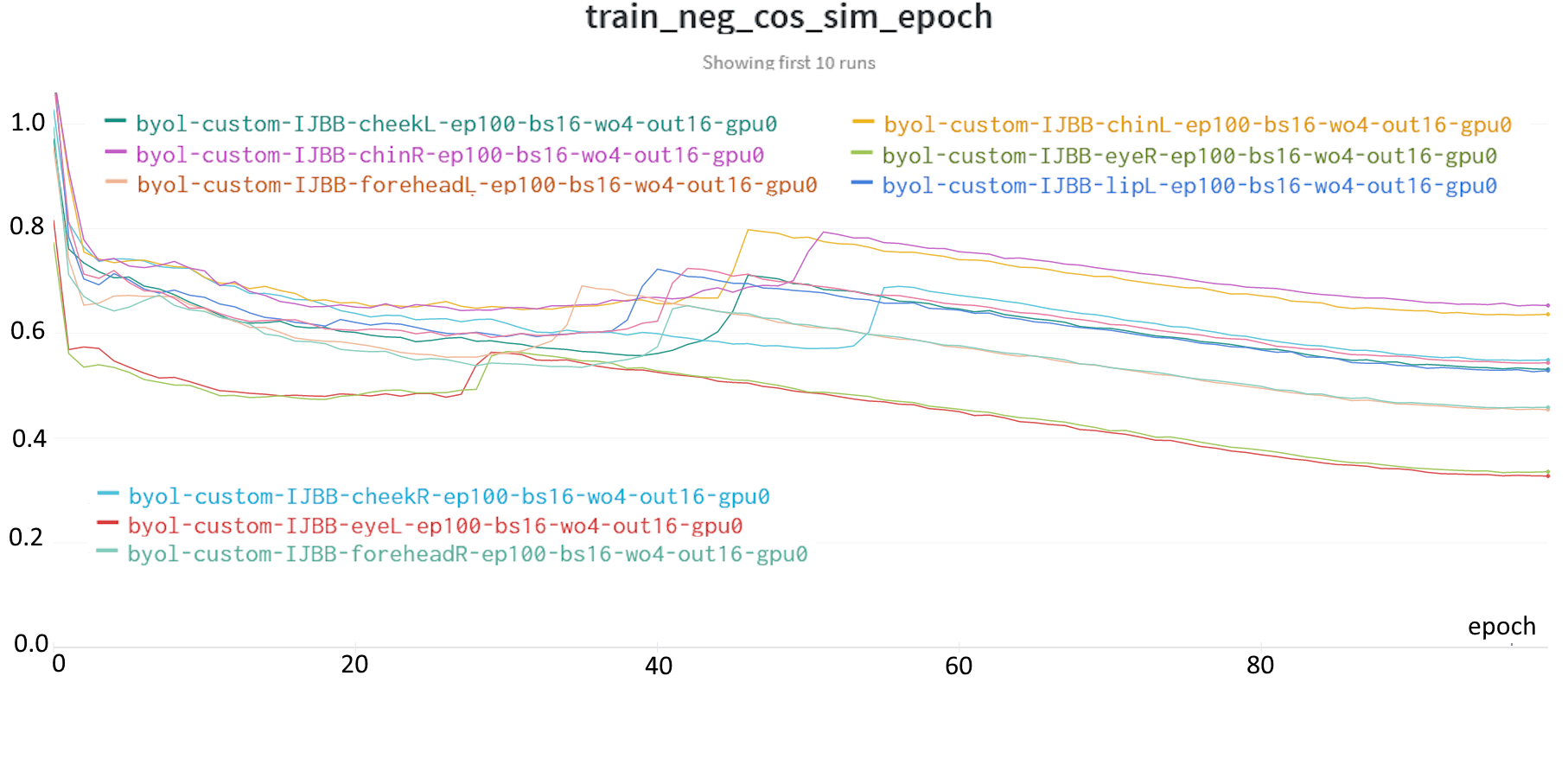}
	\includegraphics[width=0.99\linewidth]{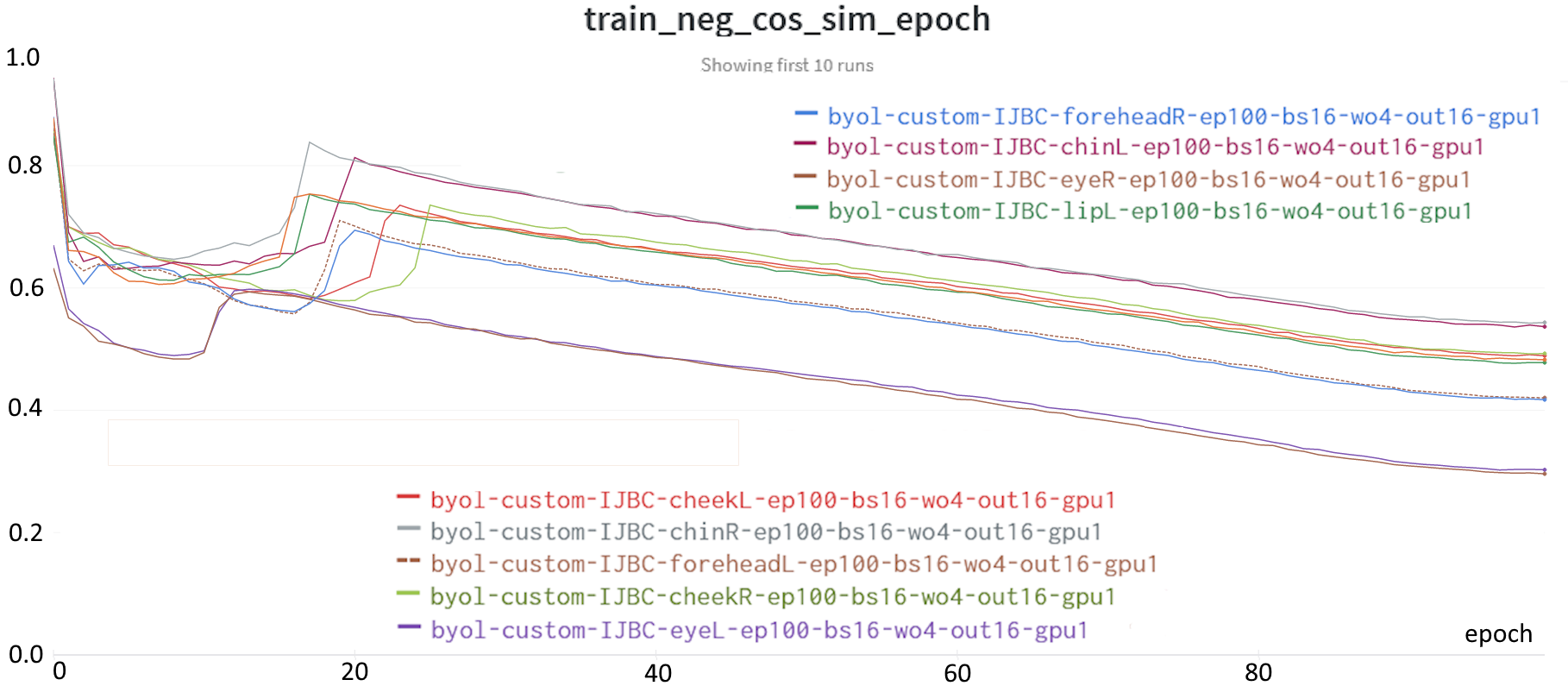}
	\caption{Decrease of target loss (inverse, negative cosine-similarity) for a selected subset of heuristically extracted patches over time during the unsupervised training of IJB-B (top) and IJB-C (bottom) dataset respectively.}
	\label{fig:BYOLTrainingPerf}
\end{figure}

The plots in Figure~\ref{fig:BYOLTrainingPerf} show the target loss (inverse, negative cosine-similarity) for a selected subset of patches over time on IJB-B (top) and IJB-C (bottom) database respectively. There is a consistent decrease of the target loss for all patches and the absolute, minimal loss-ranking for several patch groups (e.g. left and right eye -- best, left chin and right chin -- worst) and thus the behaviour and results are comparable for both datasets. We explicitly want to note that these results are in a similar range but much more consistent in comparison to the work presented in~\cite{Winter:9922905}, although the final loss seems visually worse in the plots compared to intermediate training stages especially for the chin-patches on IJB-B embedded training. 

In order to check the feasibility of the self-supervised embeddings learned with the method described in Section~\ref{sec:SelfSupervisedEmbedding}, we applied the learned patch representations to a simple face verification task according to the IJB-$x$ verification protocols. Both the IJB-B and IJB-C verification protocols consist of dedicated images used for the verification task. In contrast to that a total 1:1 evaluation would be too complex and would need too much time. Note that the original protocol defines a dedicated set of face images from a single person to build a so called template representation of a face. This is simply done by averaging all the feature vectors from the face image set. For generating the query templates procedure we follow the same pipeline for patch-extraction as described before and obtain a 16-dimensional feature vector for each patch through projecting the image patches on the embedding learned.
The IJB-$x$ verification protocol then simply uses the cosine-similarity distannce between query and template features to calculate a matching score.

The performance obtained can be best visualized in a detection error tradeoff curve (a special form of a receiver-operating curve) depicting the false-match versus false-non-match rates (FMR, FNMR) for a certain threshold of the algorithm. In particular they are defined by $FMR = \frac{FP}{N}$ and $FNMR =~\frac{FN}{P}$,
where $FP$ is the number of incorrectly accepted faces (should be rejected),  $FN$ is the number of incorrectly rejected faces (should match), and $P$ and $N$ indicate the total number of matches/non-matches in the ground truth respectively. 

\begin{figure}[htbp]
	\centering
	\includegraphics[width=0.9\linewidth]{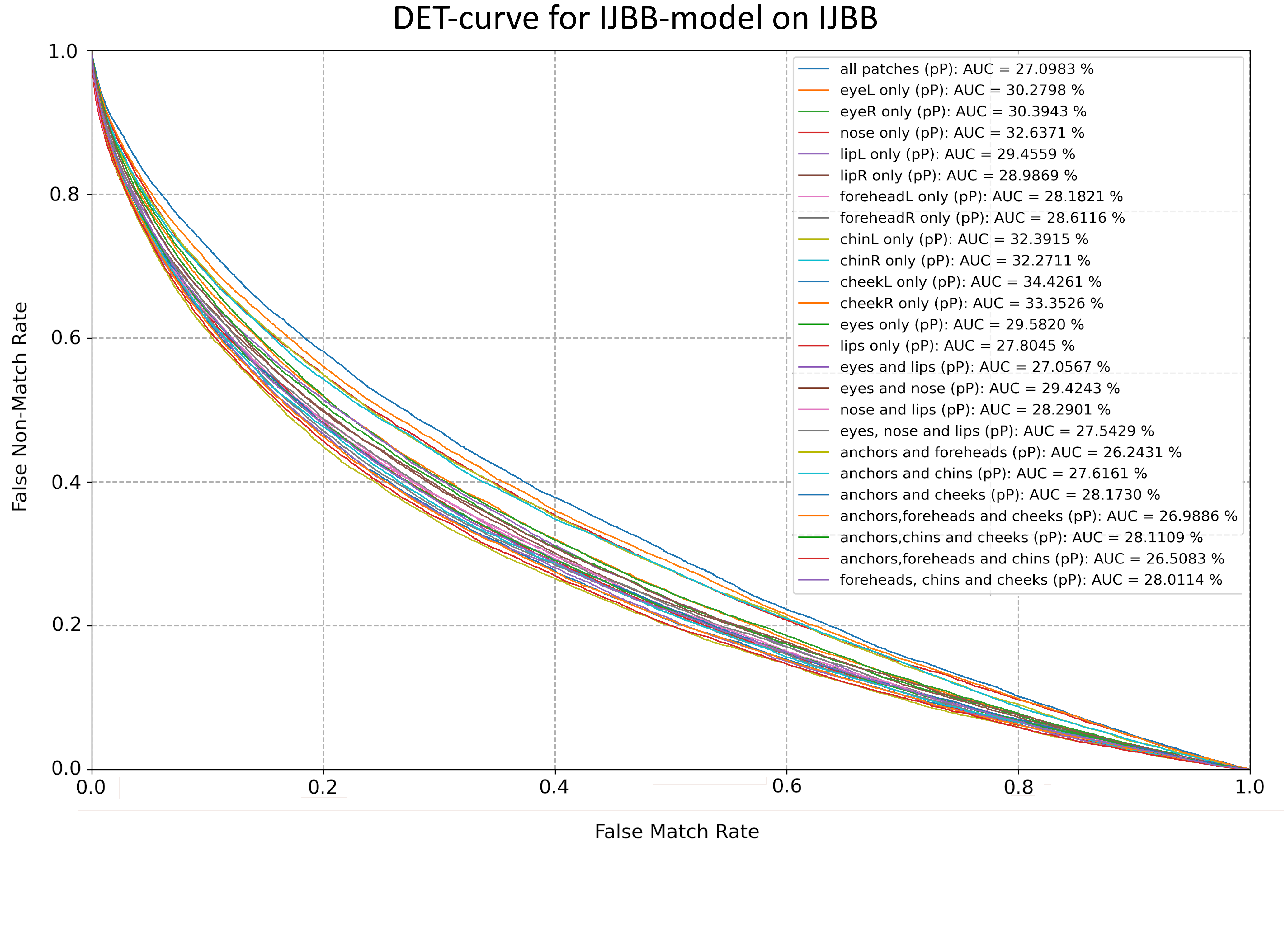} 
	\includegraphics[width=0.9\linewidth]{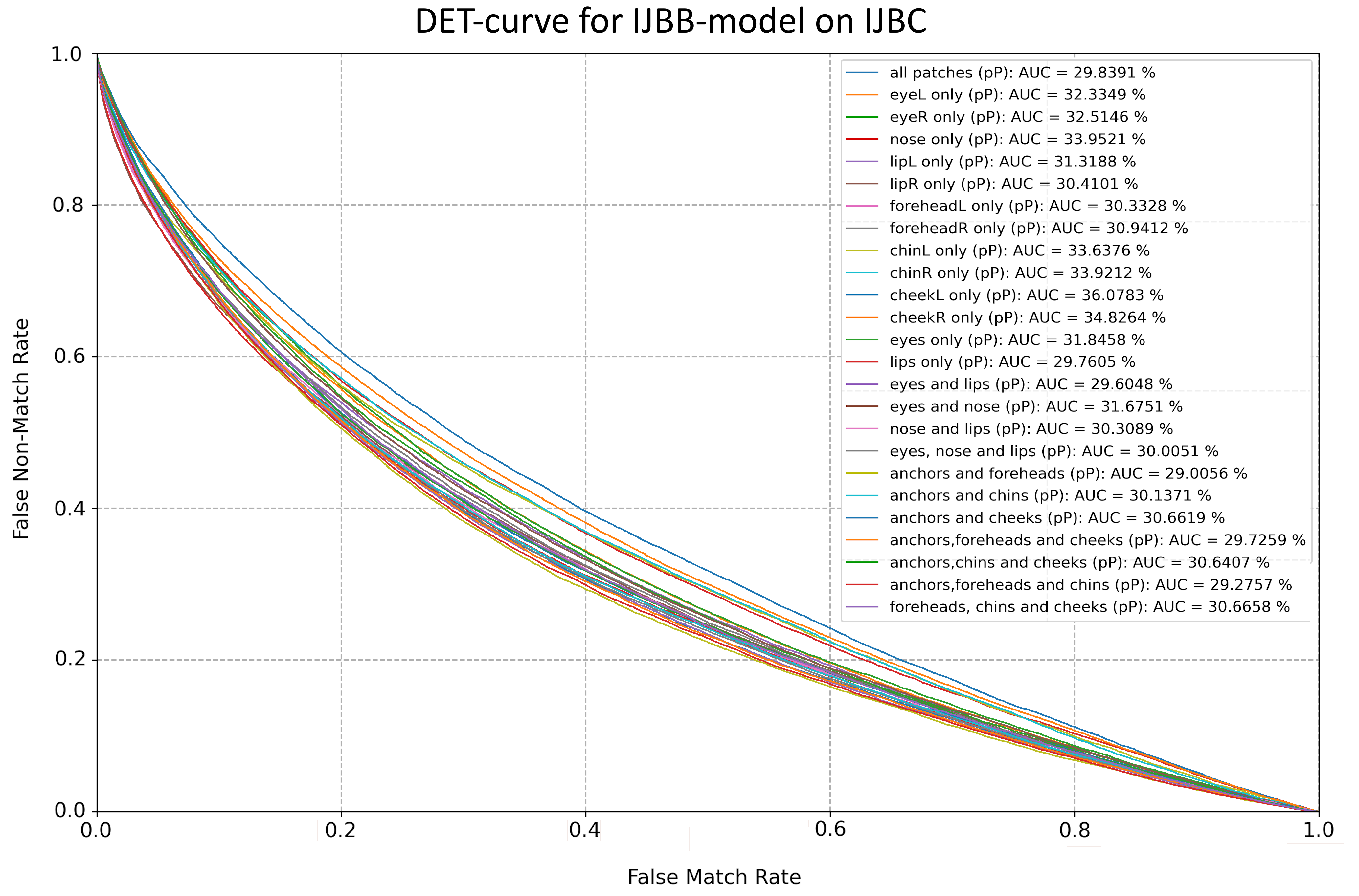}
	\caption{DET curves according to the IJB-B 1:1 verification protocol using the learned embeddings on IJBB (top) and IJBC (bottom) respectively for each individual type of face-patches.}
	\label{fig:IJBB_Model_VerificationPerf}
\end{figure}

\begin{figure}[htbp]
	\centering
	\includegraphics[width=0.9\linewidth]{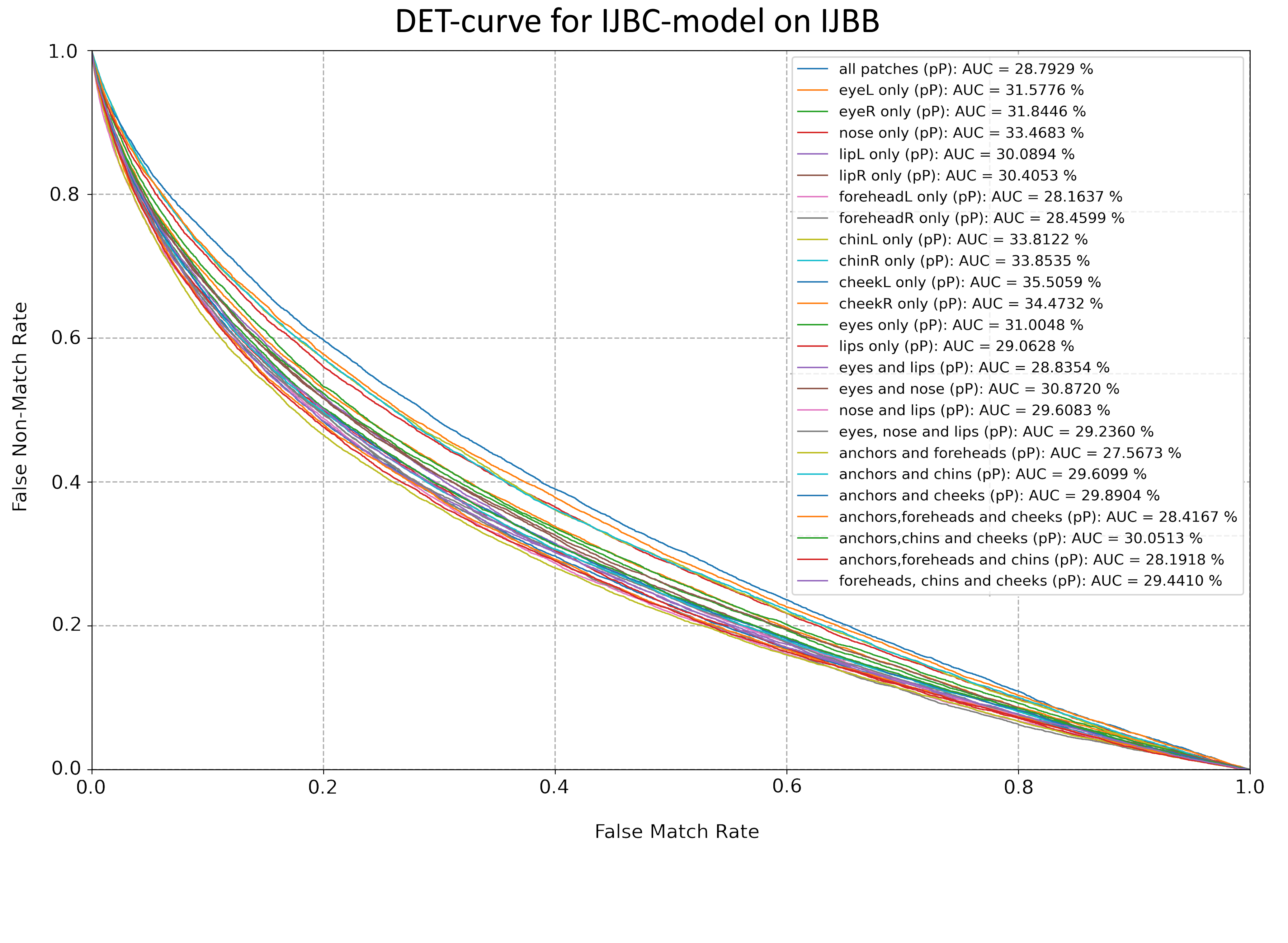}
	\includegraphics[width=0.9\linewidth]{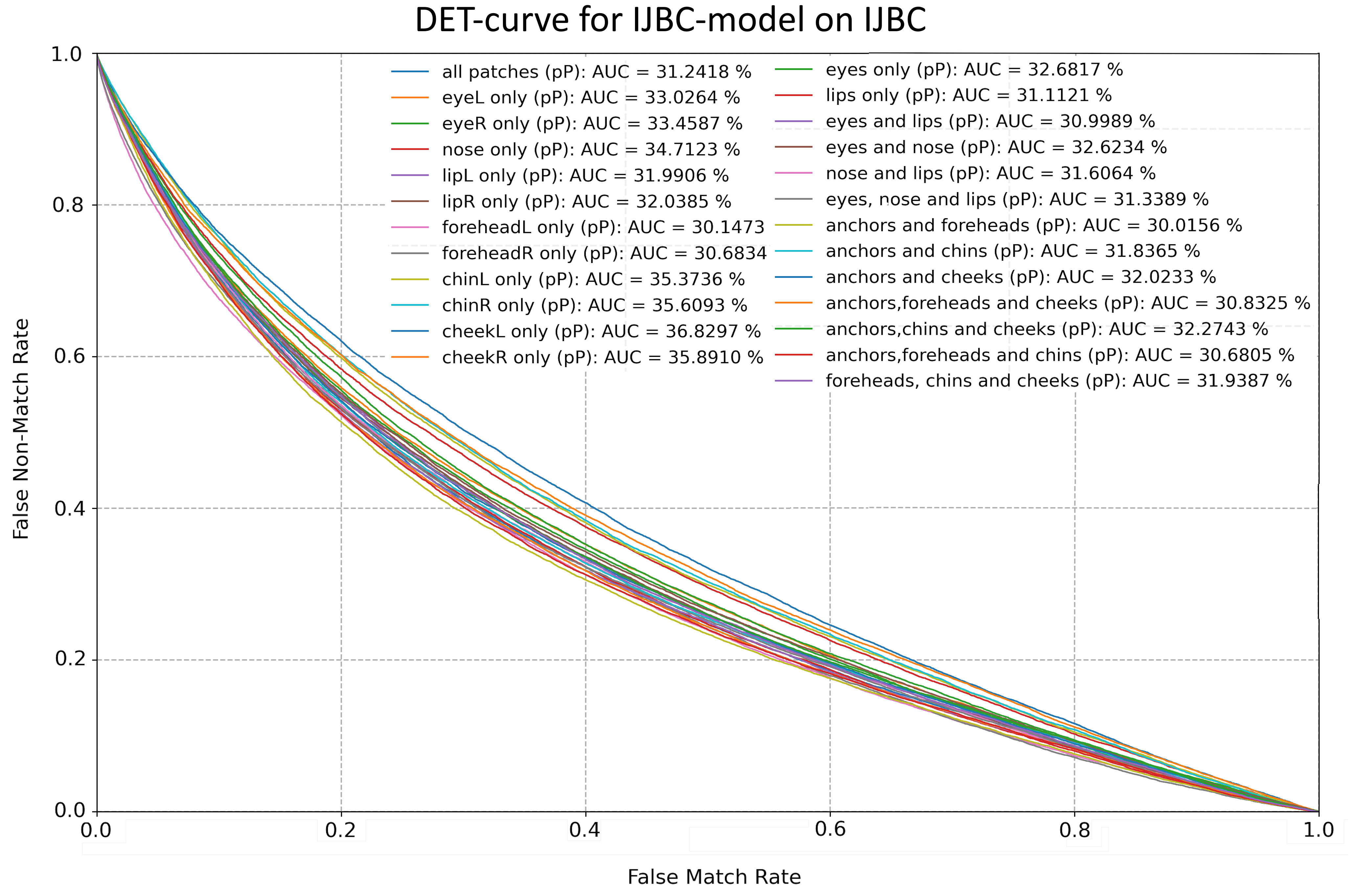}
	\caption{DET curves according to the IJB-C 1:1 Verification protocol using the learned embeddings on IJBB (top) and IJBC (bottom) respectively for each individual type of face-patches. 
	}
	\label{fig:IJBC_Model_VerificationPerf}
\end{figure}

\

The DET curves are calculated for each patch-type separately. The Figures~\ref{fig:IJBB_Model_VerificationPerf} and~\ref{fig:IJBC_Model_VerificationPerf} (for the IJB-B and IJB-C dataset respectively) clearly show that the performance of the verification approach using a single patch-feature individually is clearly above randomness (which would be a diagonal line) and thus the embeddings calculated provide in principle meaningful information. Compared to results of the original experiment described in~\cite{Winter:9922905} the results for calculating the embeddings on IJB-B dataset (both verification protocols) are similar but more consistent. 

Note that the origin of the detection curve's axes is in the lower left corner of the figures. Hence an ``ideal'' detector having no false matches and no false non-matches would be L-shaped and cross that origin. This leads to an area-under-curve value identical to zero (AUC = 0) and in consequence lower AUC-values indicate better performance of the algorithm.

\begin{figure}[htbp]
	\centering
	\includegraphics[width=0.49\linewidth]{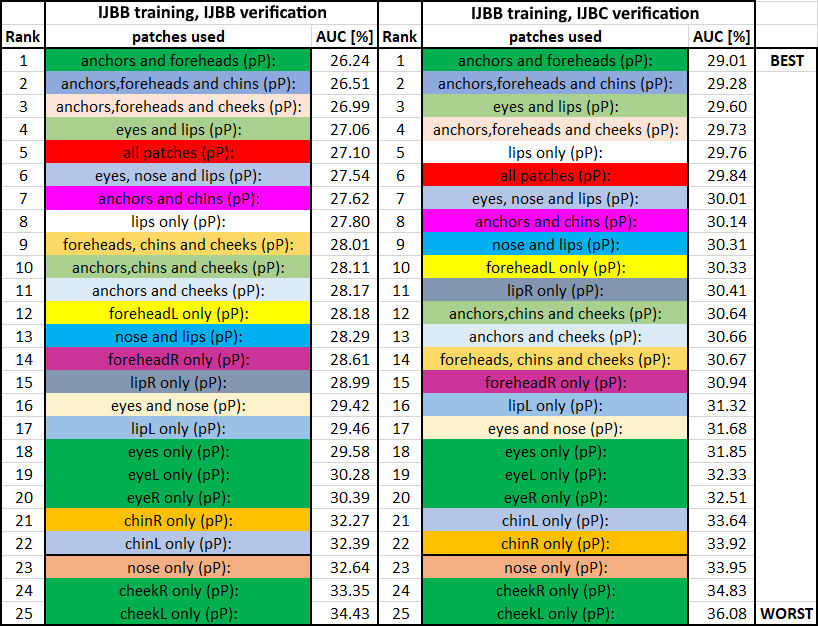} 
	~\includegraphics[width=0.49\linewidth]{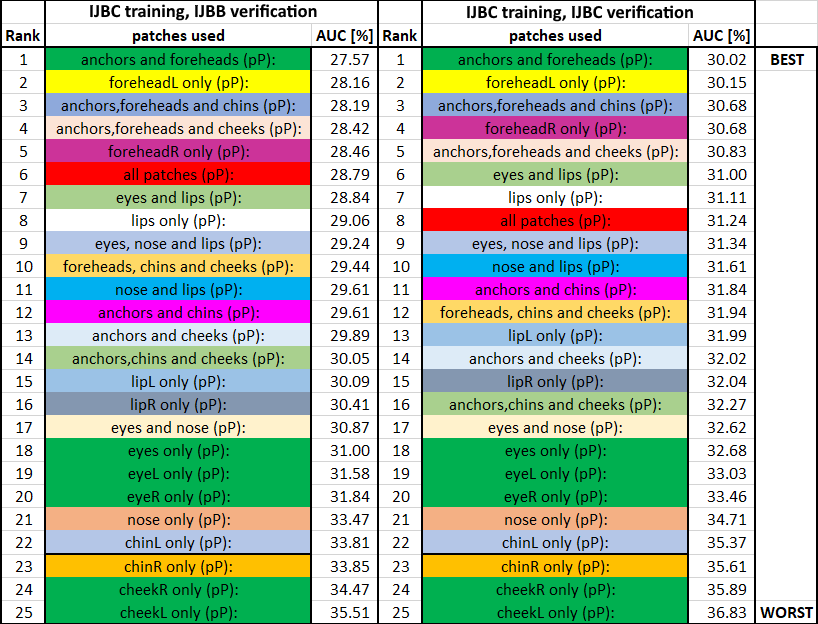}
	\caption{Ranked and colour-coded AUC values for various embedding types (IJB-B and IJB-C embeddings) and different patch locations.}
	\label{fig:rankedColorResults}
\end{figure}

To get an idea about the individual contributions of various face patches and combinations we ranked the individual face patch according to their performance (area under curve). The results are shown in Figure~\ref{fig:rankedColorResults} where we colour coded the individual patch locations as well the combinations for different verification protocols and the two datasets the embedding has been learned on (the same color is used for a dedicated combination in different settings). 

We can easily see the consistent ranking of face patch locations and can conclude from Figures’~\ref{fig:IJBB_Model_VerificationPerf},~\ref{fig:IJBC_Model_VerificationPerf} and~\ref{fig:rankedColorResults} that 
the combination of patches outperform single patch verification alone as expected. Moreover we can deduce the tendency that the five anchor-points detected by Retina-Face (eyes, nose and lips) 
and forehead (single and combination patches) are consistently better than cheek, chins and eyes (alone). These observation is true regardless of the dataset on which the embedding is calculated on. So in summary we conclude that both datasets allow us to calculate feasible representations.

As a final note we mention also that we made the same experiments using the face detection and anchor point values of IJB-C dataset instead of RetinaFace's anchor point detection method. But this lead to no substantial differences and we can conclude that the method used for the selection of anchor points is not critical.

\subsection{Experiments regarding performance of our approach in the the video archive documentation context}

As the computational effort for calculation of the embedding is very extensive and the availability of sufficient training samples of the target database is not guaranteed in advance, it is natural to use the embeddings used on IJB-B or IJB-C to train an Explainable Boosting Machine (EBM) on the properties of the target dataset (in our case the YouTube Faces dataset). As a first step it is necessary to extract proper feature representations which encode each candidate verification face pair in a single vector. We describe this procedure in the following. 

\subsubsection{Feature extraction for a face verification scenario using EBMs}
\label{ssec:FeatExtract4Verify}
As a first step we apply the learned embedding to the each of the face patches extracted from each face. Note that in addition to the 16-dimensional feature vector obtained, we include the binary information on visibility of face patches (caused by extreme vertical rotation) as an additional binary feature [0, 1]. Thus we end up with an $11$ x $17$ dimensional description for each face where a final normalization step is applied on the entire feature vector. The normalization step can be done individually for each patch or on the entire feature vector, and we found empirically, that per-patch normalization of the feature vectors (normalization for each group of 17 features for one single patch) provided best results.

In order to train the EBM for a verification task, we have provided both the query and the template LIBF at the same time. Thus we encode the comparison of the 187-dimensional LIBFs for query ($L_q$) and template features ($L_t$) directly in one single verification feature representation ($V$). This vector can be directly used for training and inferencing with the EBM. 
According the procedure proposed by~\cite{Winter:9922905} we use a simple concatenation or stacking of the query and template LIBFs ($V_c = L_{q,1},..,L_{q,187}, L_{t,1},..,L_{t,187}$) thus resulting in a 374 dimensional verification-feature which can the be directly used to train the EBM for matching and non-matching faces binary encoded as $[0,1]$.

\subsubsection{Verification performance when training EBM using YouTube Faces}

In order to estimate the verification performance of a specifically trained EBM for the YouTube Faces dataset we applied a 1:1 face verification protocol (without aggregation over similar faces of a single person) on randomly selected frames for unique persons and trained the EBM for predicting the correct verification labels according to Section~\ref{ssec:FeatExtract4Verify}. Note that it is crucial to use a balanced selection of matching and non-matching face images for an efficient training of the EBM. 

\begin{table}[]
	\centering
	\begin{tabular}{ccccc}
		\toprule
		\textbf{\textbf{Samples per video}} &    1    &    10    &    50    &   100    \\ \midrule
		\textbf{train-samples}        &  1349   &  13949   &  69599   &  139499  \\
		\textbf{test-samples}        &   860   &   8599   &  42999   &  86099   \\
		\textbf{$CVR_{val}$}         & 99.93\% & 99.99\%  & 99.99\%  & 99.99\%  \\
		\textbf{$CVR_{test}$}        & 58.37\% & 59.15\%  & 59.83\%  & 59.21\%  \\
		\textbf{time(s)}           &   93    &   784    &   4710   &   6711   \\ \midrule[1pt]
		\textbf{\textbf{Samples per video}} &   150   &   200    &   250    &   300    \\ \midrule
		\textbf{train-samples}        & 209699k &  278599  &  346999  &  419699  \\
		\textbf{test-samples}        & 128699  &  172199  &  215499  &  258299  \\
		\textbf{$CVR_{val}$}         & 99.99\% & 100.00\% & 100.00\% & 100.00\% \\
		\textbf{$CVR_{test}$}        & 60.62\% & 62.34 \% & 59.23\%  & 61.38\%  \\
		\textbf{time(s)}           &  22977  &  36078   &  34237   &  55873   \\ \bottomrule
	\end{tabular}
	\caption{	
		Train/validation ($CCR_{val}$) and test set ($CCR_{test}$) correct classification rates for EBM trained on and applied to YouTube Faces dataset using a 1:1 single image verification protocol for a different number of training and testing samples.}
	\label{tbl:EBMonYTF}
\end{table}

Some of the obtained results are shown in Table~\ref{tbl:EBMonYTF}. The time used for EBM training increases almost linearly with the number of samples per video or total train-samples respectively. Moreover it tuns out that it is not reasonable to use more than 200 samples per video. However, unfortunately it  turns out that due to the low number of unique, distinctive face images in the YouTube Faces dataset (see Section~\ref{ssec:YouTubeFaces}) the EBM training tends to heavily overfit and thus this specific training on and tuning towards the properties of the target-database is not feasible. 

So instead of that we propose to train the EBM on IJB-B or IJB-C dataset respectively and investigate how the obtained EBM-based classifier generalizes on an (unknown) target dataset, in particular, the YouTube Faces dataset used in the video archive documentation use case proposed.  

\subsubsection{Verification performance when training EBM using IJB-B and IJB-C }
\label{ssec:IJBB_IJBC_verificationPerformance}
Training an Explainable Boosting Machine 
for the video verification task without specific adaptation to the dataset proposed is reasonable, as the computational effort for calculation of the embedding is very extensive and the availability of sufficient training samples of the target database is not guaranteed in advance. 
Thus we apply the 1:1 face verification protocol on randomly selected subsets of IJB-B and IJB-C unique persons from different media and train the EBM for predicting the correct verification label. 

Due to the large number of images in IJB-B or IJB-C, the number of potential positive matches is suitable for always providing a balanced match/no-match training/validation set. In particular we select a defined number of matching face image pairs per person ($mNPUID$) to ensure balancing of samples regardless the number of images per person available. The non-matching face image pairs per person are selected in the same way.  

In order to find a good setting and coevally test the performance of the EBM classifier learned, we separated a distinct, non-overlapping set of persons before training and obtained an independent test set. The results of that evaluation are shown in Tables~\ref{table:innerPerf_IJBB} and~\ref{table:innerPerf_IJBC} respectively. 

\begin{table}[]
	\centering
	\begin{tabular}{ccccc}
		\toprule
		\textbf{\textbf{mNPUID}}        &   60    &   90    &   180   &   230   \\ \midrule
		\textbf{train-samples}         &  154k   &  232k   &  465k   &  594k   \\
		\textbf{test-samples}         &   66k   &  100k   &  199k   &  255k   \\
		\textbf{$CVR_{val}$}          & 86.29\% & 86.64\% & 87.25\% & 87.52\% \\
		\textbf{$CVR_{test}$}         & 75.91\% & 77.55\% & 80.16\% & 81.07\% \\
		\textbf{$recall$ | $s_{ver}>0.99$}   & 6.77\%  & 7.99\%  & 10.13\% & 10.51\% \\
		\textbf{$precision$ | $s_{ver}>0.99$} & 99.82\% & 99.88\% & 99.79\% & 99.69\% \\ \midrule[1pt]
		\textbf{\textbf{mNPUID}}        &   280   &   330   &   380   &         \\ \midrule
		\textbf{train-samples}         &  723k   &  852k   &  982k   &         \\
		\textbf{test-samples}         &  310k   &  365k   &  421k   &         \\
		\textbf{$CVR_{val}$}          & 87.61\% & 87.68\% & 87.55\% &         \\
		\textbf{$CVR_{test}$}         & 81.62\% & 82.24\% & 82.60\% &         \\
		\textbf{$recall$ | $s_{ver}>0.99$}   & 10.82\% & 11.32\% & 11.21\% &         \\
		\textbf{$precision$ | $s_{ver}>0.99$} & 99.66\% & 99.73\% & 99.73\% &         \\ \bottomrule
	\end{tabular}
	\caption{
		Train/validation ($CCR_{val}$) and test set ($CCR_{test}$) correct classification rates for EBM applied to IJB-B dataset using a 1:1 single image verification protocol for different settings of positive matches per unique person ($mNPUID$).}
	\label{table:innerPerf_IJBB}
\end{table}

For the IJB-B dataset best results on the independent test set are obtained for selecting $mNPUID=380$ which leads to a correct classification rate of $p_{val}=87.55\%$ for the training and $p_{test}=82.60\%$ for the totally independent test samples respectively. 
\begin{table}[]
	\centering
	\begin{tabular}{ccccc}
		\toprule
		\textbf{\textbf{mNPUID}}        &   30    &   60    &   90    &   120   \\ 
		\midrule
		\textbf{train-samples}         &  148k   &  297k   &  445k   &  593k   \\
		\textbf{test-samples}         &   64k   &  127k   &  191k   &  254k   \\
		\textbf{$CVR_{val}$}          & 82.39\% & 82.33\% & 82.51\% & 82.49\% \\
		\textbf{$CVR_{test}$}         & 73.45\% & 74.78\% & 76.06\% & 76.72\% \\
		\textbf{$recall$ | $s_{ver}>0.99$}   & 4.47\%  & 6.49\%  & 7.66\%  & 8.09\%  \\
		\textbf{$precision$ | $s_{ver}>0.99$} & 99.68\% & 99.95\% & 99.88\% & 99.84\% \\
		\textbf{time(s)}            &  1561   &  6146   &  12228  &  26899  \\ 
		\midrule[1pt]
		\textbf{\textbf{mNPUID}}        &   150   &   180   &   210   &   240   \\ 
		\midrule
		\textbf{train-samples}         &  742k   &  890k   &  1038k  &  1186k  \\
		\textbf{test-samples}         &  318k   &  381k   &  445k   &  508k   \\
		\textbf{$CVR_{val}$}          & 82.43\% & 82.41\% & 82.53\% & 82.37\% \\
		\textbf{$CVR_{test}$}         & 77.07\% & 77.56\% & 77.99\% & 78.31\% \\
		\textbf{$recall$ | $s_{ver}>0.99$}   & 8.46\%  & 8.87\%  & 9.11\%  & 9.35\%  \\
		\textbf{$precision$ | $s_{ver}>0.99$} & 99.87\% & 99.87\% & 99.86\% & 99.90\% \\
		\textbf{time(s)}            &  56012  &  46762  & 109267  &  84263  \\ 
		\bottomrule
	\end{tabular}
	\caption{
		Train/validation ($CCR_{val}$) and test set ($CCR_{test}$) correct classification rates for EBM applied to IJB-C dataset using a 1:1 single image verification protocol for different settings of positive matches per unique person ($mNPUID$).}
	\label{table:innerPerf_IJBC}
\end{table}
Similar results are obtained for 			
the more complex IJB-C dataset by selecting $mNPUID=240$ which leads to a the correct classification rate of $p_{val}=82.37\%$ for the training and $p_{test}=78.31\%$ for the independent test samples respectively. 

Moreover, for the IJB-C dataset (Table~\ref{table:innerPerf_IJBC}) we can also clearly see that the time needed for training is $O(n)$ in terms of the number of training samples. 
Note that both on the IJB-B and IJB-C datasets higher values of $mNPUID$ do not provide substantially better results regarding qualitative performance, but result in a significant increase in runtime. We assume this is caused by increasing caching requirements of the evaluation machine.

\begin{figure}[htbp]
	\centering
	\includegraphics[width=0.95\linewidth]{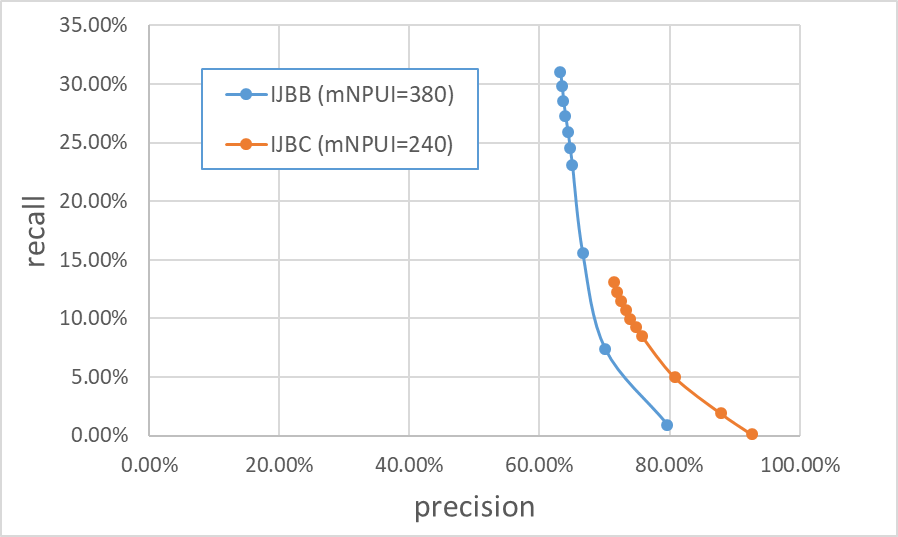} 
	\caption{Performance of classifiers with the best selected  $mNPUID$ trained on IJB-B and IJB-C embeddings on several thresholds $s_{ver}$ on.}
	\label{fig:IJBB_IJBC_Th90_Comp}
\end{figure}

For the following experiments we also continued only using the IJB-C embedding as it turned out, that IJB-C embeddings will not only generalize better because of the higher variance and complexity of the source database, but also provide better results when applying the verification threshold $s_{ver}=0.99$. This can be directly seen in the graphical comparison of the performance results obtained (Figure~\ref{fig:IJBB_IJBC_Th90_Comp}) when applying IJB-B and IJB-C embeddings to the video archive documentation use case with different verification thresholds (see Table~\ref{table:IJBB_IJBC_90Perf_DiffThresholds} in Section~\ref{sec:Appl2UseCase}).

\subsubsection{Application to the Video Archive Documentation use-case}
\label{sec:Appl2UseCase}

As the promising verification rates obtained above motivate a direct, naive application of the trained EBM to our face verification scenario for video archives, we used the (integral) verification probabilities returned by the EBM for sample video pairs as a verification score ($s_{ver}$) in the evaluation setup described in Section~\ref{sec:results}. Unfortunately we obtained bad results and a deeper investigation revealed, that the main requirement for our video archive scenario is the extremely high distinctiveness (i.e. precision) of individual face matches. This can only be achieved by setting the recognition threshold for explainable matches very strict to 0 or 1 for non-matching and matching faces respectively, coevally missing more ambiguous samples in the score range inbetween. 

Table~\ref{table:IJBB_IJBC_90Perf_DiffThresholds} shows several results for different thresholds applied to our EBM-based explaination approach in the video archive scenario. 
Although the recall rates are in the same range (up to 10+\%) to the ones shown in Table~\ref{table:innerPerf_IJBC}, the decrease in precision from $99.9\%$  to $80.8\%$ (for the IJB-C based embedding) is evident. We argue, that this is mainly caused by the change of the scenario -- in other words, the price paid for applying the EBM trained on another dataset.

As a reasonable selection for the verification threshold in the archive documentation use case (providing an barely acceptable recall)
we select the verification score $s_{ver}=0.99$ as a trade-off threshold. 
Note that these are also the settings used for the previous experimental recall/precision values shown in Tables~\ref{table:innerPerf_IJBB} and~\ref{table:innerPerf_IJBC}.

In summary, these results show that the EBM-based explaination approach cannot be used as a stand-alone verification across datasets, but in combination with the highly distinctive ArcFace approach the explanations might be used when the verification score ($s_{ver}$) of the EBM is high.

\begin{table}[]  
	\centering
	\begin{tabular}{c|ccc|ccc}
		\toprule
		\textbf{embedding}             &         ~          &       IJB-B       &        ~        &         ~          &       IJB-C       &        ~        \\ \toprule
		\textbf{min.\ $s_{ver}$} & \textbf{precision} & \textbf{accuracy} & \textbf{recall} & \textbf{precision} & \textbf{accuracy} & \textbf{recall} \\ \midrule
		0.979           &      63.21\%       &      58.84\%      &     31.06\%     &      71.40\%       &      56.36\%      &     13.06\%     \\
		0.98           &      63.47\%       &      58.69\%      &     29.82\%     &      71.95\%       &      56.20\%      &     12.29\%     \\
		0.981           &      63.70\%       &      58.50\%      &     28.54\%     &      72.53\%       &      56.02\%      &     11.49\%     \\
		0.982           &      63.99\%       &      58.33\%      &     27.24\%     &      73.23\%       &      55.87\%      &     10.73\%     \\
		0.983           &      64.37\%       &      58.17\%      &     25.92\%     &      73.97\%       &      55.70\%      &     9.98\%      \\
		0.984           &      64.69\%       &      57.96\%      &     24.53\%     &      74.81\%       &      55.54\%      &     9.24\%      \\
		0.985           &      65.03\%       &      57.74\%      &     23.11\%     &      75.75\%       &      55.37\%      &     8.50\%      \\
		0.99           &      66.62\%       &      56.34\%      &     15.57\%     &      80.79\%       &      54.43\%      &     4.99\%      \\
		0.995           &      70.10\%       &      54.64\%      &     7.37\%      &      87.87\%       &      53.41\%      &     1.92\%      \\
		0.999           &      79.68\%       &      52.95\%      &     0.92\%      &      92.66\%       &      52.67\%      &     0.12\%      \\ \bottomrule
	\end{tabular}

	\caption{
		Performance measures for the EBM-based classifier with $mNPUID=380$ for the IJB-B based embedding and $mNPUID=240$ for the IJB-C based embedding applied to Video Archive Documentation scenario for different recognition thresholds $s_{ver}$.}
	\label{table:IJBB_IJBC_90Perf_DiffThresholds}
\end{table}

\subsection{Communicating explanation}

In a first approach, it is natural to use the interactive, built-in visualization capabilities of the EBM using Microsoft's \textit{InterpretML} framework (\url{https://github.com/interpretml/interpret})~\cite{MW_noriInterpretmlUnifiedFramework2019}.
We gain global insights into the EBM-based classifier trained to mimic a face verification task by analysing the visualisations of the mean absolute importance scores for different features and feature pairs for the best verification models obtained on IJB-B and IJB-C (see Section~\ref{ssec:IJBB_IJBC_verificationPerformance}), respectively.

\begin{figure}[htbp]
	\centering
	\includegraphics[height=9cm, width=\linewidth]{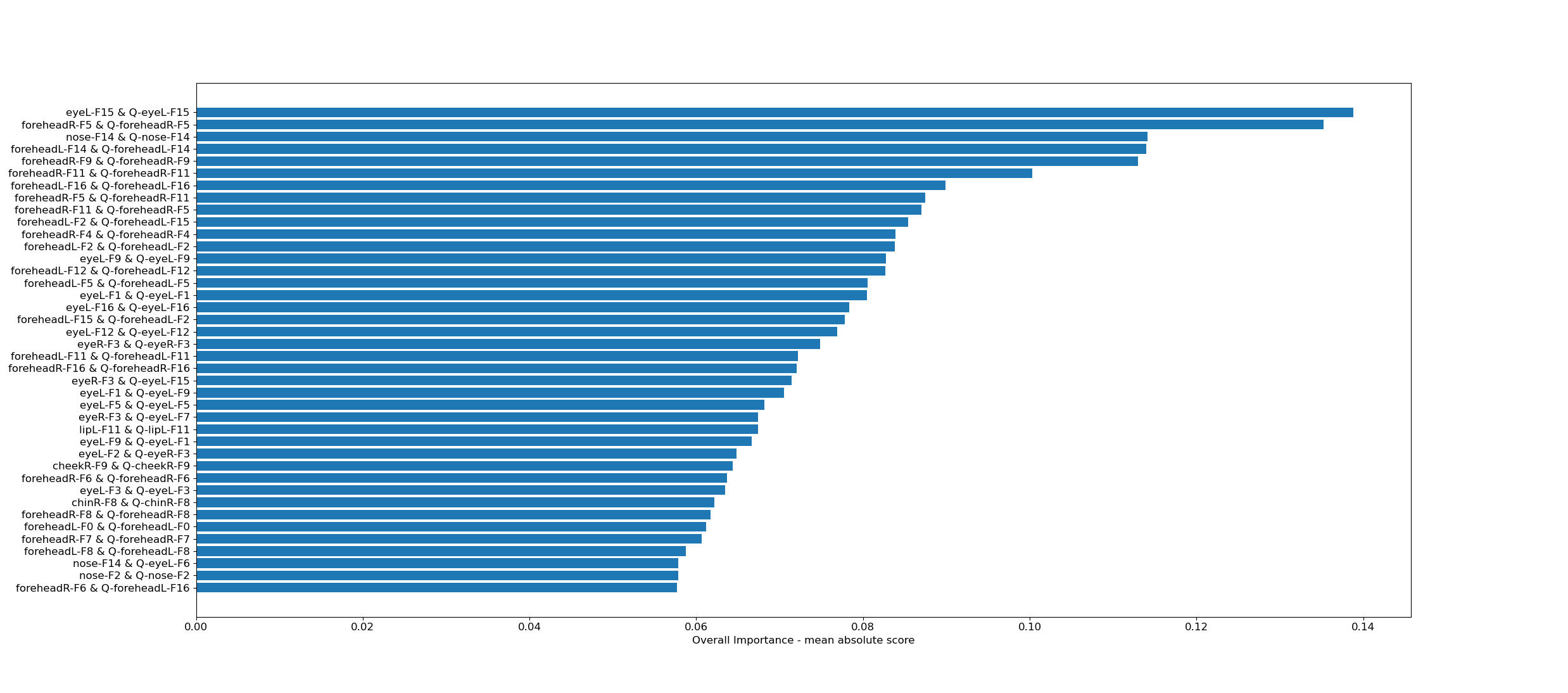} 
	~\includegraphics[height=9cm, width=\linewidth]{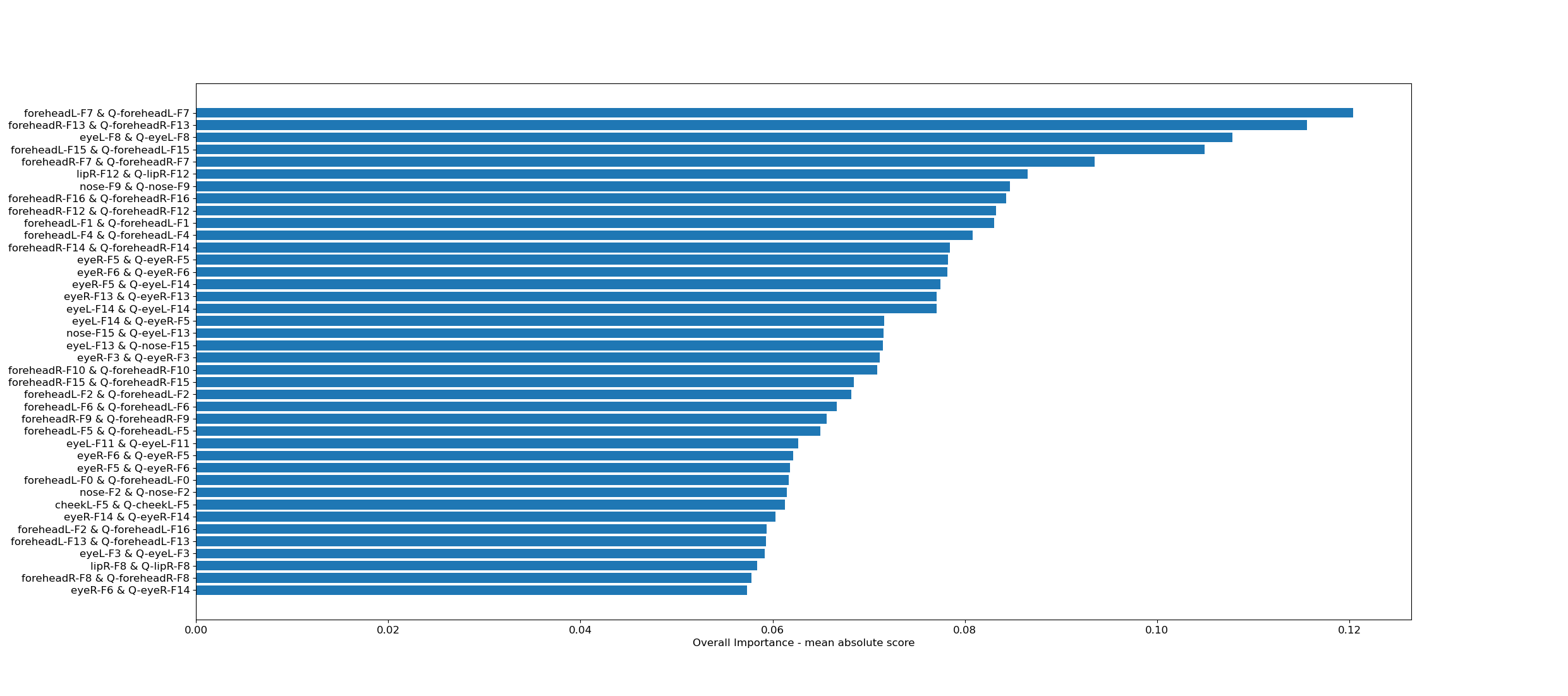}
	\caption{Global explanations for the stacked verification features  ($V_c$) calculated for the best IJB-B (top) and IJB-C (bottom) verification models obtained.}
	\label{fig:ExplainGlobal}
\end{figure}

Figure~\ref{fig:ExplainGlobal} depicts the 40 most important contributions of features as well as their correlations to the decision of the classifier. There is an obvious prioritisation for pairwise correlations between identical face parts -- mostly foreheads and eyes for both databases. This is well in line with the observations from Section~\ref{sec:ExpEmbeddingPerformance} and Figure~\ref{fig:rankedColorResults}, where also foreheads and eyes are among the top important features for verifying the embeddings' performance.

In addition, it is also interesting how individual features of an arbitrary instance contribute to the verification output. Thus we analysed a large number of matching and non-matching face ´images using the already optimized IJB-C embedding based verification model. 

\begin{figure}[]
	\centering
	\includegraphics[height=0.245\textheight]{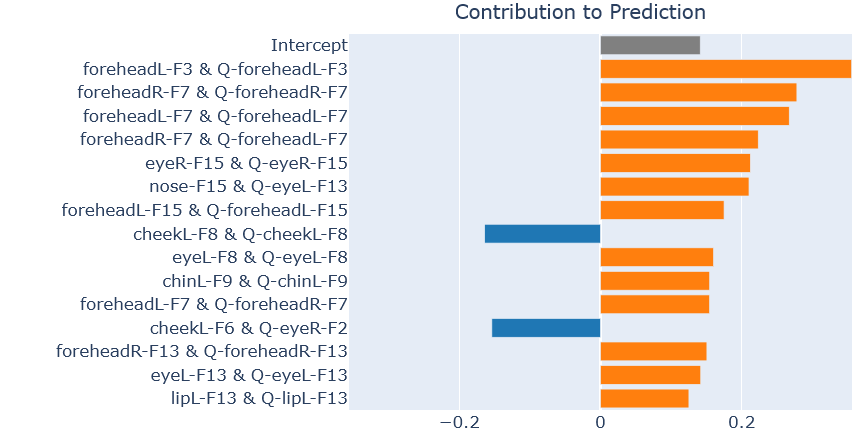}
	\includegraphics[height=0.2\textheight]{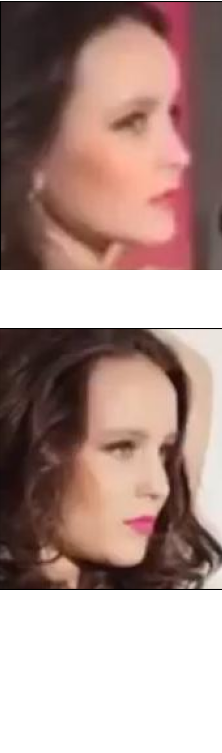}
	(a)
	\includegraphics[height=0.245\textheight]{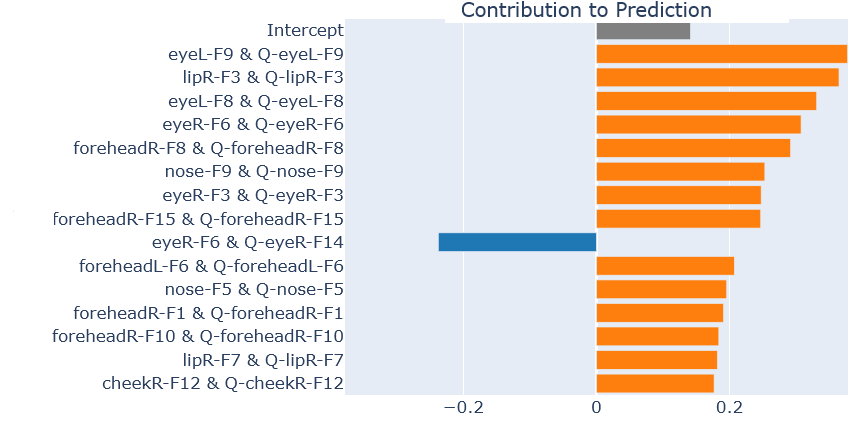}
	\includegraphics[height=0.2\textheight]{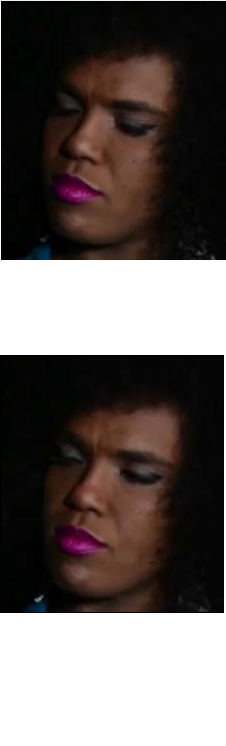}
	(b)
	\includegraphics[height=0.245\textheight]{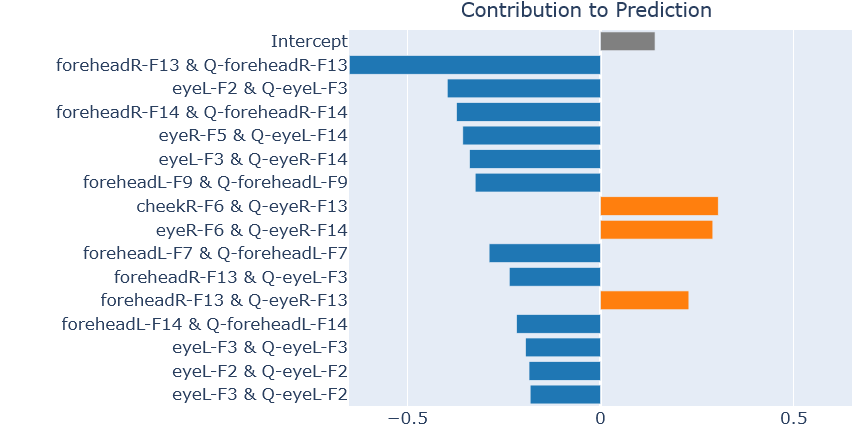}
	\includegraphics[height=0.2\textheight]{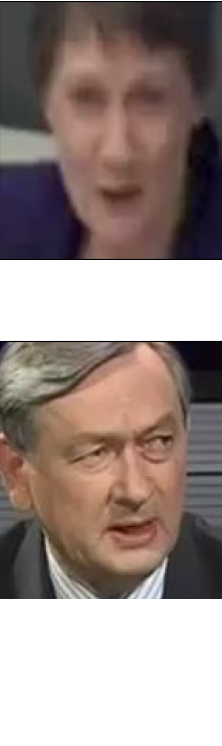}
	(c)
	\includegraphics[height=0.245\textheight]{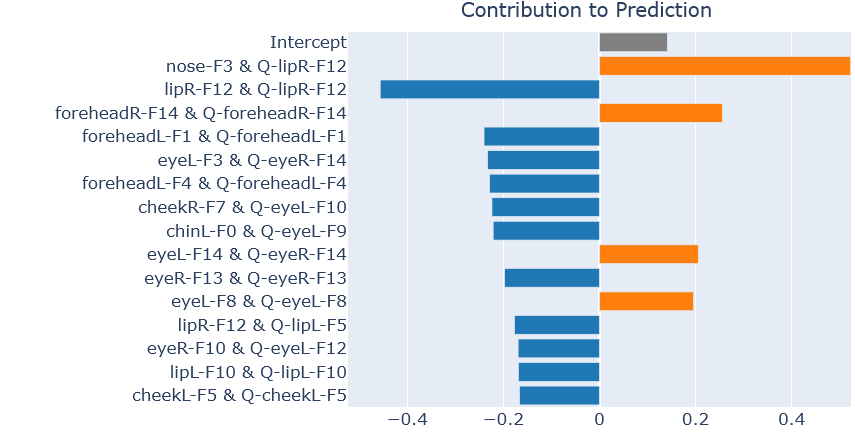}
	\includegraphics[height=0.2\textheight]{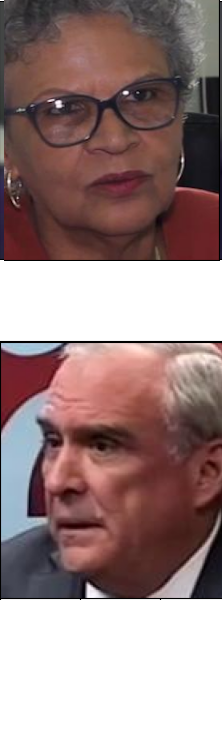}
	(d)
	\caption{Examples for explanations with high confidence features values for (a,b) matching and (c,d) non-matching faces.}
	\label{fig:explanations}
\end{figure}

Figure~\ref{fig:explanations} shows some matching and one not matching examples of face images as well as their corresponding explanations. Note that the explanations on the left side of each match-pair depicts the 15 most important contributions to the decisions made by our proposed verification feature encoding.

The first example in Figure~\ref{fig:explanations}(a) shows a typical example for a matching face where the main votes come the forehead and eye's region. As expected, the EBM correctly prioritizes pairwise correlations in our verification feature over single feature dimensions. The cheek-parts tend to vote in favour of different faces, but therefore we argue that this caused by the profile-view of query. The second example (b) is a very challenging one due to the low structure and almost total black background. Here we can see that the main matching parts are around eyes, lips and nose, i.e. the centre parts of the face with the exception of a single eye's dual feature combination.

Regarding the explanations of non-matching features we can see a quite common focus on foreheads and eyes only in Figure~\ref{fig:explanations}(c). Although there are some votes for similar face based on cheeks and partially eye, forehead feature combinations impact the verification votes correctly for different persons. 

A different situation is given for the last example in Figure~\ref{fig:explanations}(d) where the main distinctive features come from the lips, but although there is a relatively high false contribution given by the inter-patch combination of nose and lip, contributions voting for different persons override such spurious, false inter-patch combinations. We have observed that such cross-path combinations are often root causes of wrong explanation contributions and thus this might offer the possibility to increase verification performance of the explainable approach by restricting the matching process to pairwise face regions or apply proper pairwise feature correlation weights.

\subsubsection{Statistical analysis of explanations} 

A detailed statistical analysis of face part contributions for the verification task is of major interest in order to better understand the explanations and potentially improve the method in future iterations. Thus we calculated local explanations for a large amount of examples from the video archive documentation  setup using the procedure described in the Section~\ref{sec:results} and produced statistics for all results obtained by a verification threshold exceeding $s_{ver}=0.99$ in the same way as for Table~\ref{table:IJBB_IJBC_90Perf_DiffThresholds}. 

In particular, we use the decision information obtained from the evaluation part of the ArcFace-based approach (Section~\ref{sec:results}) and accumulated the individual contributions of the explanations voting for a single face patch's feature dimension or for a certain binary feature correlations for each decision type, -- i.e. true positive (TP), false positive (FP), true negative (TN) or false negative (FN) -- separately (see Table~\ref{table:statExplanations1} for the related statistics).

\begin{table}[tb]
	\centering	
	\begin{tabular}{|c|c|c|c|}
		\hline
		true positives (TP) & false positives (FP) & true negattives (TN) & false negatives (FN) \\ \hline
		42654        &        10092         &         2352         &         614          \\ \hline
	\end{tabular}
	\caption{Overall number of significant explanations obtained in the Video-Archive Documentation use case ($s_{ver}>=0.99$).} 
	\label{table:statExplanations1}
\end{table}

\begin{figure}[htbp]
	\centering
	\includegraphics[width=\linewidth]{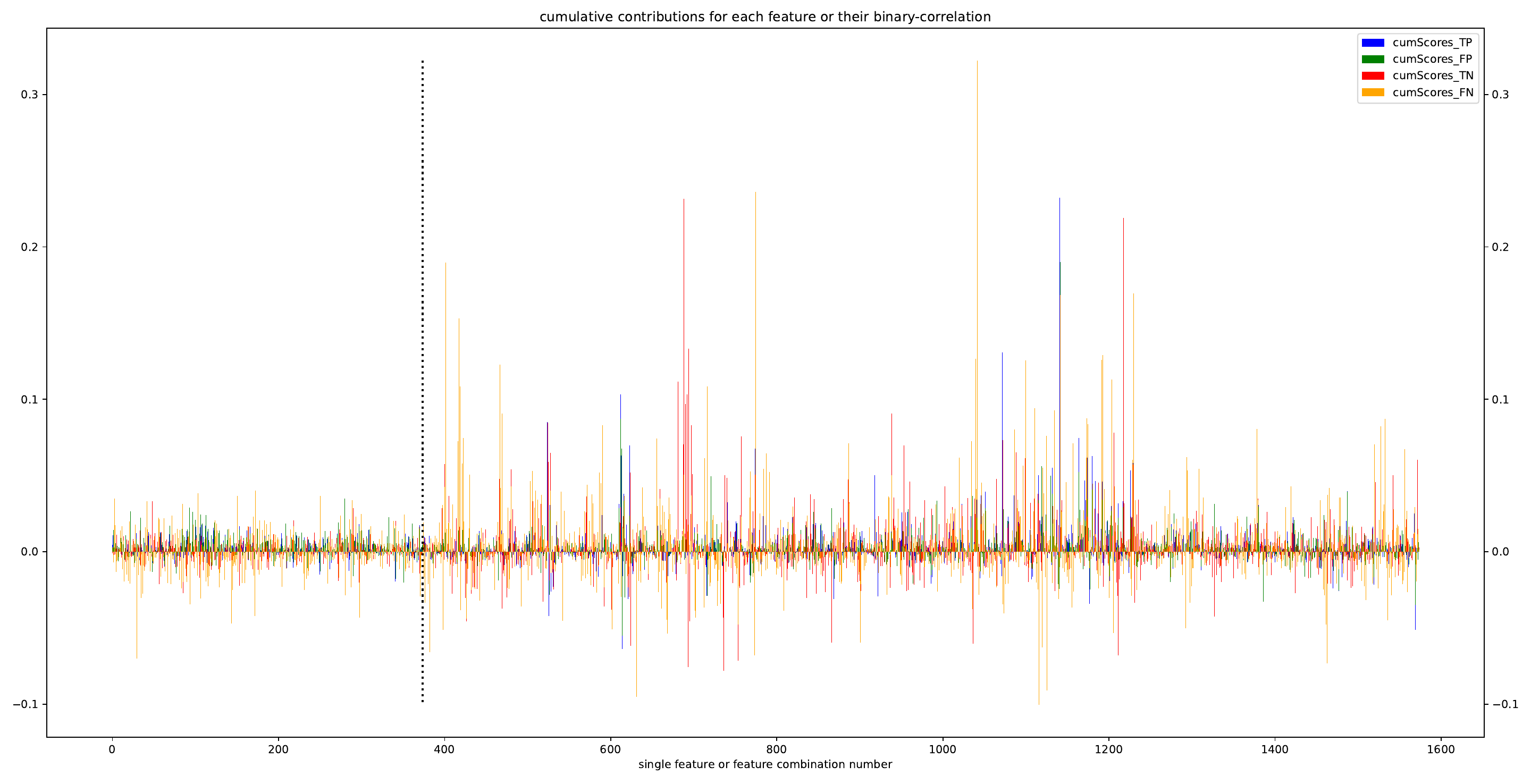} 
	\caption{Bar plot of cumulative contributions for each feature or their binary correlation in the explanations obtained in the video archive documentation use case. The black dotted line separates single feature explanations from combinations.}
	\label{fig:overallBarPlot}
\end{figure}

In order to get a first insight, we plot the cumulative contributions for each feature or their binary correlation in a simple bar plot (see~Figure~\ref{fig:overallBarPlot}). Note that for a better comparison of the different types of the decisions and in order to have cumulative contributions in a similar scale, we had to normalize each type of contribution by the overall number of decisions above the verification threshold detected (Table~\ref{table:statExplanations1}). In addition, we also inverted the cumulative contributions for negatively estimated decisions (TNs, FNs) so that correctly voting contributions are above the $x$-axis (point upwards) and all wrong voting contributions point downwards (below the $x$-axis).

It is obvious, that there is a clear tendency for single, high cumulative contributions on certain positions mainly in the right part of the graph, but this requires a more detailed investigation. At first we can observe, that for the left part of the graph the sums vary around the $x$-axis. This is the region where only single features explanations have been cumulated (the dotted line separates single feature explanations from feature combinations). This indicates that there is not much information gained from these features and this is in agreement with the observations made when inspecting the global explanations in Figure~\ref{fig:ExplainGlobal}, as described earlier in this subsection. In constract, we can find many high cumulative sums for certain explanations for the remaining parts where feature combinations have been formed. 

\begin{figure}[htbp]
	\includegraphics[width=0.9\linewidth]{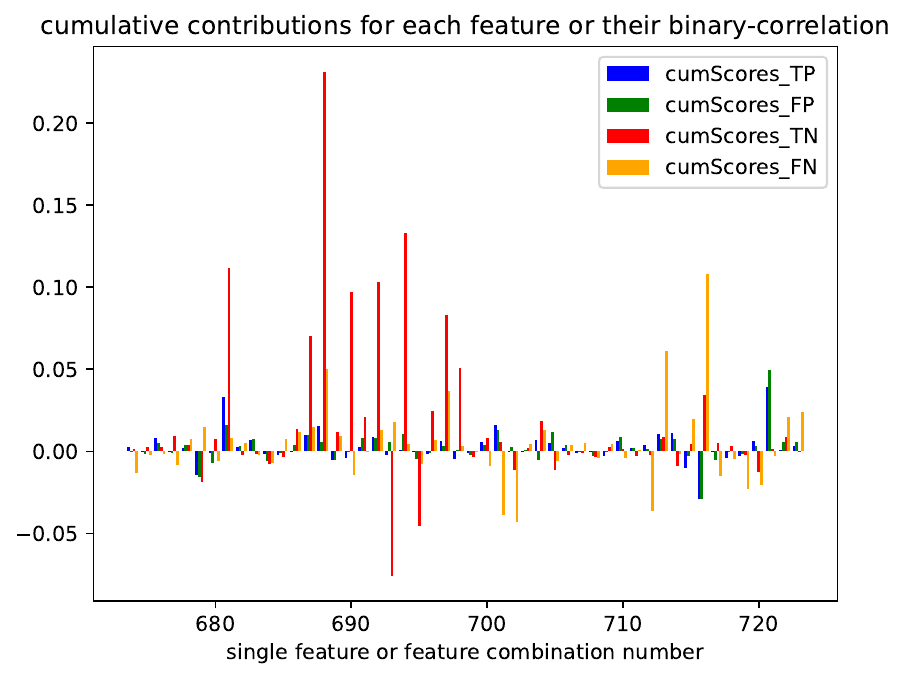}
	(a) 
	\includegraphics[width=0.9\linewidth]{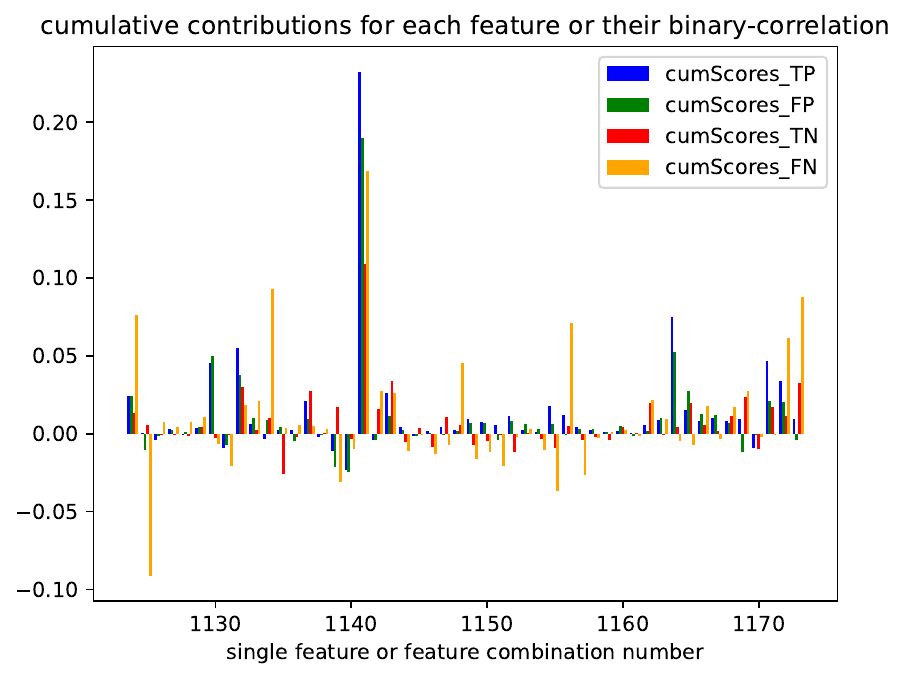}
	(b) 
	\caption{Zoomed in regions of Figure~\ref{fig:overallBarPlot} for better visibility.}
	\label{fig:individualBarPlots1}
\end{figure}

\begin{figure}[htbp]
	\includegraphics[width=0.9\linewidth]{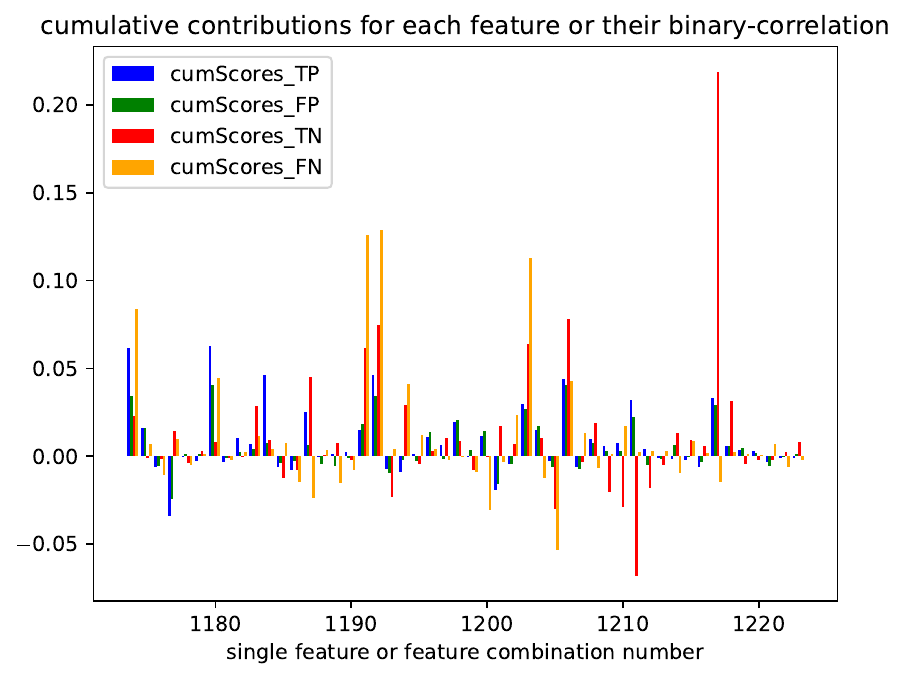}
	(a) 
	\includegraphics[width=0.9\linewidth]{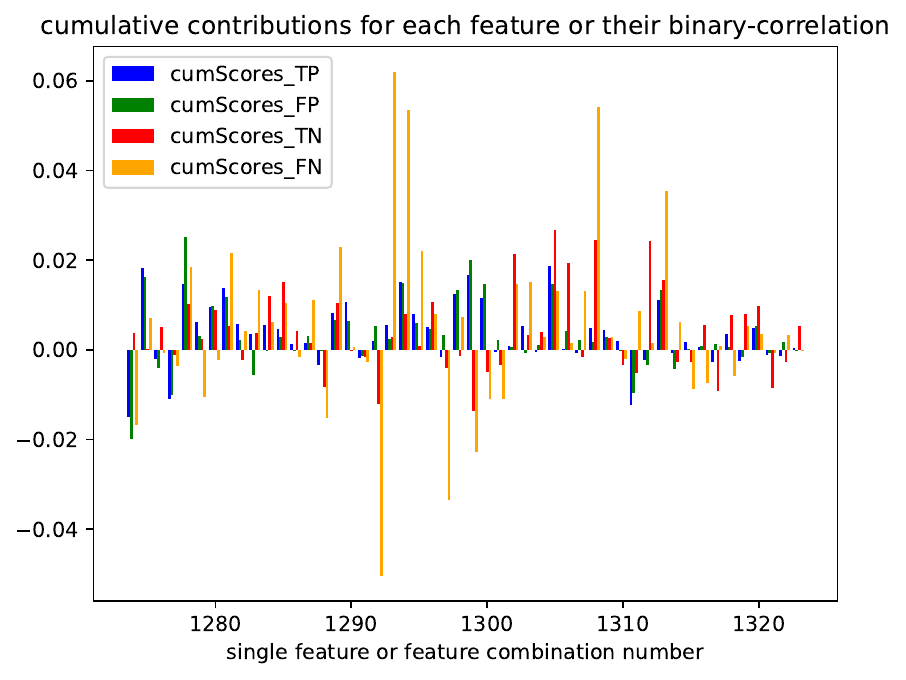}
	(b)
	\caption{Zoomed in regions of Figure~\ref{fig:overallBarPlot} for better visibility.}
	\label{fig:individualBarPlots2}
\end{figure}

Due to the high amount of individual cumulative sums (1,574 in total) it is very difficult to show everything in detail in a single plot, but we manually inspected the graphs and show some zoomed in graphs in the following (see Figures~\ref{fig:individualBarPlots1} and~\ref{fig:individualBarPlots2}).  


In all the individual bar plots we can observe that we can distinguish between several major types of cumulative contributions behaviour.

The first one is the ideal case, when all single cumulative feature sums (for TP, FP, FN, TN respectively) belonging to a single feature or feature combination are positive (pointing upwards, above the $x$-axis). A typical example therefore is shown in Figure~\ref{fig:individualBarPlots2}(a) around the feature combination numbers 1191 and 1192. Hence we can interpret them as a good feature or good binary feature combination, as most of the contributions vote and explain for the correct decision.

The second type has the property that all cumulative feature and feature-combination sums are negative (they all point downwards, below the $x$-axis) is also a beneficial case, because that means that these dimensions are always wrong and should at best not be considered at all for further decisions (i.e. can be omitted). Such an example is for instance shown in Figure~\ref{fig:individualBarPlots2}(b) around the feature combination number 1311.  

The third type shows a mixture of positive and negative cumulative feature dimensions pointing upwards or downwards the $x$-axis for a singe feature or feature combination. This is a bad case because as we do not know a priory for what the explanations vote. The explanations are somewhat doubtful and thus we cannot decide, if they are correct or not. A typical example for such a case is shown Figure~\ref{fig:individualBarPlots1}(a) around the feature combination 716. 

In order to get an automatized, overall rating of the type of all the individual features or binary combinations we have to implement a greedy heuristics for automatic categorization, because it is simply not possible to graphically rate them all manually. 
We first check for features or feature combination that consistently show a high absolute cumulative contribution. In order to be not overly strict for that criterion we allow for a 5\% tolerance
with respect to the highest cumulative value for a specific feature dimension. This means if one of these criteria hold, we rate the explanation dimension of high or low importance for the verification procedure respectively. The feature combinations rated as as low importance ones might be discarded as all the explanations were misleading.

If the minimum and maximum cumulative values have different sign we distinguish on the basis of the values' spread between noisy cases with low absolute contribution, and problematic cases with both large positive and negative contributions. The latter case is the worst, because we cannot distinguish if the contributions have positive or negative effects without any additional information., while the noisy features or feature combinations can also be discarde because of their overall small contributions. 

The distinction between the noisy and problematic case is based on the consideration, that the single features' cumulative score ranges provide an estimation for the background noise. Hence we take twice the median of the individual dimensions as a threshold and rate the feature (correlation) as problematic, if all cumulative scores for FPs, TPs, FNs and TNs exceed the thresholds. 

In total we end up with 319 strong and 108 discard-able feature combinations, while 1,095 are labelled noisy and only 52 as problematic. Of the single feature explanation, 292 are noisy and only 13 problematic. This is in agreement with a graphical estimation of the noise spread from the single feature part (left part) in Figure~\ref{fig:overallBarPlot}.

\subsubsection{Improved visualization of explanations}

Based on the information about the importance of the individual feature's importance, we propose to produce an improved visualization of the explanations aligned with the LIBF-method proposed (see Section~\ref{sec:LIBF}). 

We create colour coded overlays of the regions extracted as described in Section~\ref{sec:HeuristicSelectionPatchLocations}, where the intensity is related to magnitude of the 10 most important individual features' contributions to the prediction. Green shaded patches support the correct decision made by the classifier while magenta coloured patches support a wrong decision. The intensity shift is calculated by adding or subtracting 255 times the normalized contributions [0;~1] to the green channel of the respective face patch. Values exceeding nominal pixel-range are clipped.

\begin{figure}[htb]
	\includegraphics[width=0.9\linewidth]{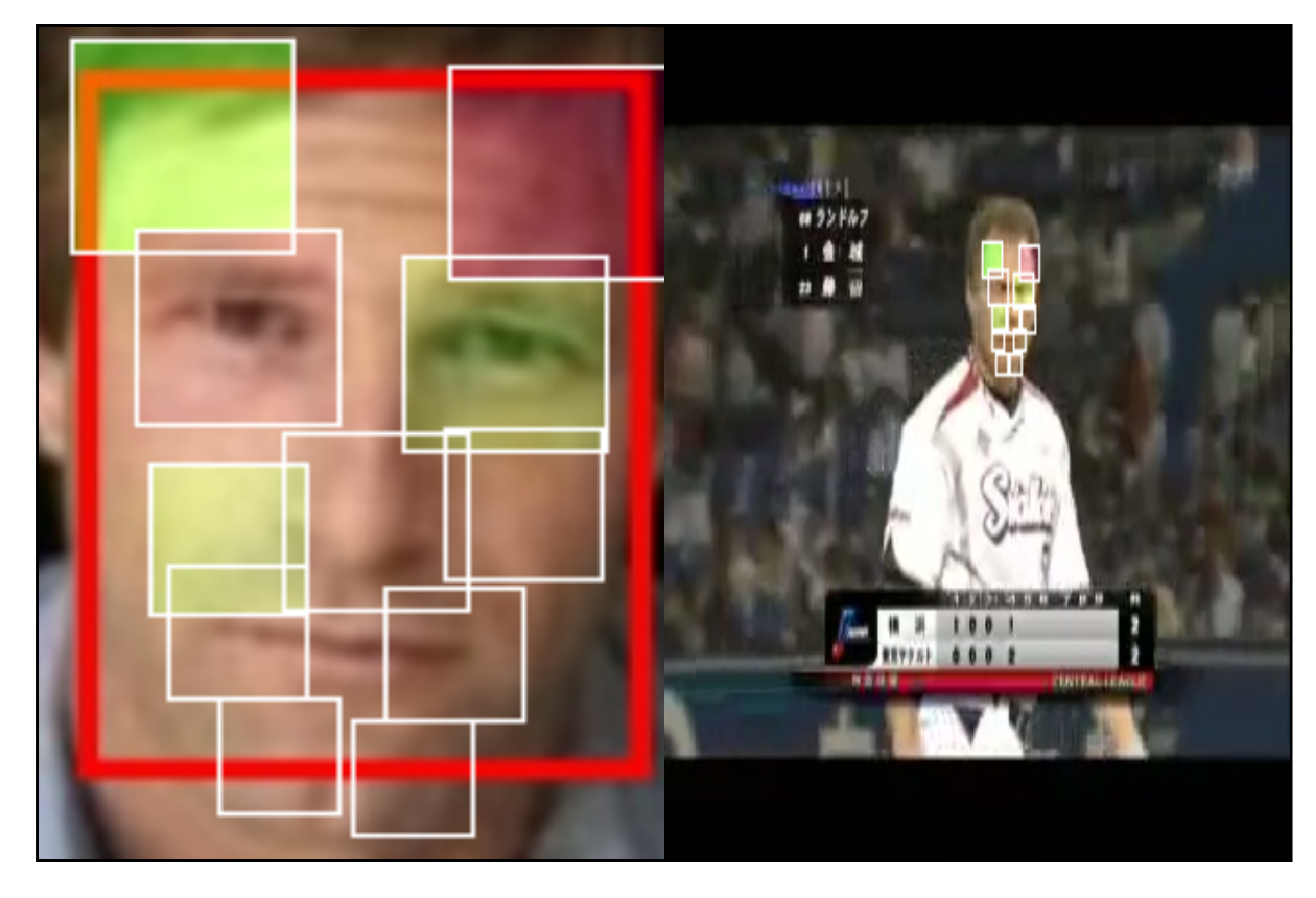}
	\caption{Improved visualization of a first example for a matching pair of faces between query images and the corresponding person's YouTube Faces key-frames.}
	\label{fig:Aaron_Guiel}
\end{figure}

An intuitive example of our improved visualization is shown in Figure~\ref{fig:Aaron_Guiel}. It shows a typical example for correctly matching a query image (left side) in the corresponding YouTube Faces key-frame (on the right side). There is an overlay of the LIBF patches indicated by the white borders. Their colour overlay indicates the magnitude and type of contribution without obstructing the background information (face pixels) for the human observer. 

In this example we have mostly same-patch and same-feature correlations between left forehead, right eye and left cheek (see Table~\ref{tbl:Aaron_Guiel} for the corresponding values) while there is a wrong/misleading no-match information from the right forehead and left eyes (magenta shaded patches). Note that the left/right indication of the patch positions is always defined from the viewpoint of the observer and the red frame (which may look like a detection-boundary) comes from the original image grabbed from DuckDuckGo.

\begin{table}[]  
	\centering
	\begin{tabular}{ccr}
		\toprule
		\textbf{query image feature} & video key-frame patch & contribution \\ \toprule
		eyeL             &         eyeR         &   0.384508    \\
		foreheadL          &      foreheadL       &   0.375255    \\
		foreheadR          &      foreheadR       &   -0.313075   \\
		eyeL             &         eyeL         &   -0.216220   \\
		foreheadR          &         eyeR         &   0.207267    \\
		cheekL            &        cheekL        &   0.201771    \\
		foreheadR          &      foreheadR       &   0.186759    \\
		foreheadR          &      foreheadR       &   0.184650    \\
		eyeL             &         eyeL         &   0.178890    \\
		eyeR             &         eyeR         &   0.174843    \\ \bottomrule
	\end{tabular}
	\caption{Textual form of explanations obtained for the example shown in Figure~\ref{fig:Aaron_Guiel}.}
	\label{tbl:Aaron_Guiel}
\end{table}

\begin{figure}[htb]
	\includegraphics[width=0.9\linewidth]{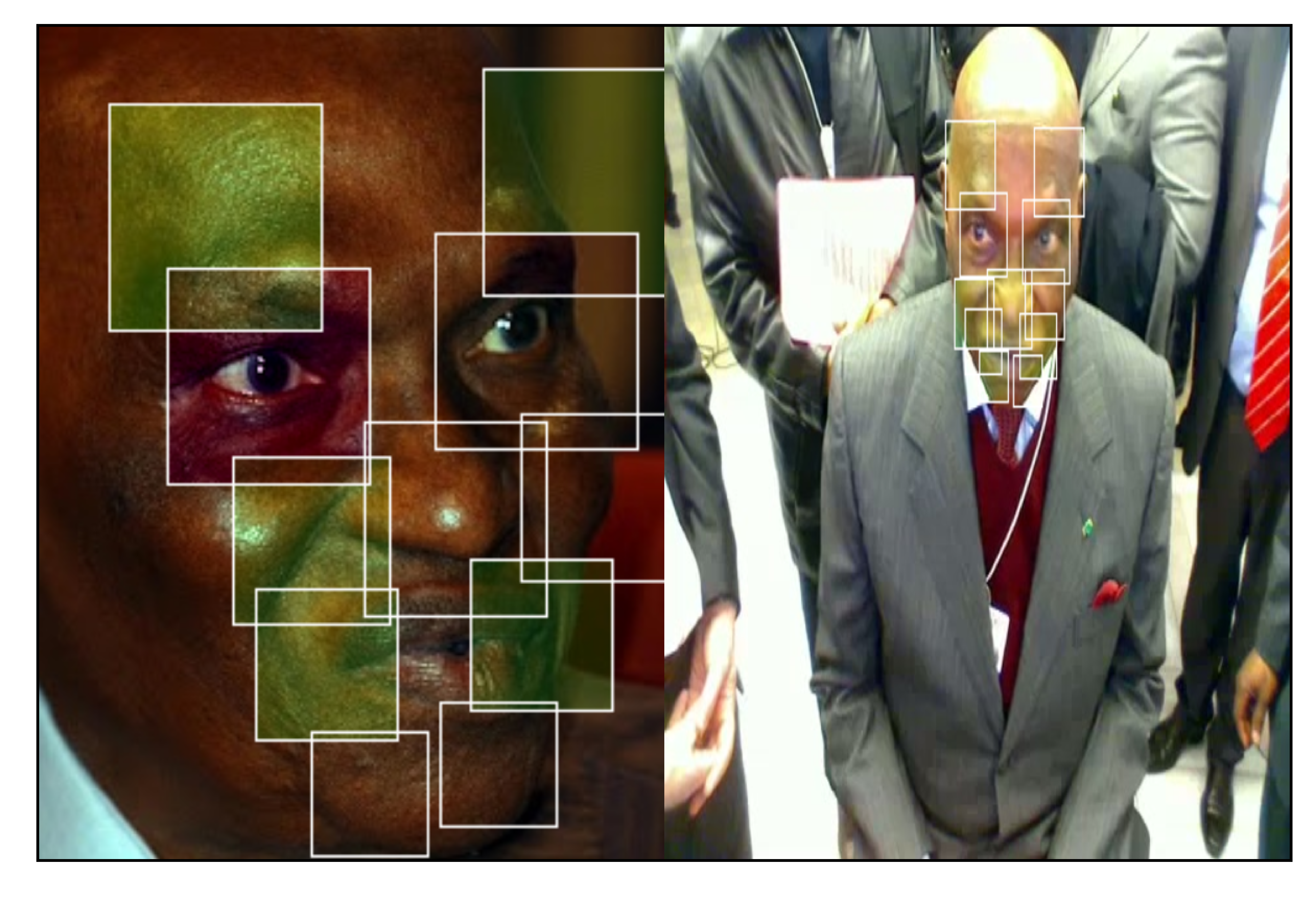}
	\caption{Improved visualization of the single features and binary features' correlation for a matching pair of faces between query images and the corresponding person's YouTube Faces key-frame.}
	\label{fig:Abdoulaye_Wade}
\end{figure}

Another example is shown in Figure~\ref{fig:Abdoulaye_Wade}, where it can be easily seen, that features related to the structure of the left-forehead, the lips and the left cheek support the correspondence decision, while the left eyes' feature correlations erroneously indicate a mismatch. Here we have also mostly same-path/same-feature correlations as listed in Table~\ref{tbl:Abdoulaye_Wade}, but also positive inter-patch relations between foreheads, chinL, eyes and nose.

\begin{table}[]  
	\centering
	\begin{tabular}{ccc}
		\toprule
		\textbf{query image feature} & video key-frame patch & contribution \\ \toprule
		foreheadL           &      foreheadL       &   0.281678   \\
		foreheadL           &      foreheadL       &   0.218950   \\
		foreheadR           &         eyeR         &   0.173441   \\
		lipL             &         lipR         &   0.157319   \\
		eyeR             &        chinL         &   0.152860   \\
		cheekL            &        cheekL        &   0.147372   \\
		eyeR             &      foreheadL       &  -0.145388   \\
		eyeL             &         eyeR         &  -0.136877   \\
		lipR             &         lipR         &   0.130624   \\
		foreheadR           &         nose         &   0.119807   \\ \bottomrule
	\end{tabular}
	\caption{Textual form of explanations obtained for the example shown in Figure~\ref{fig:Abdoulaye_Wade}.}
	\label{tbl:Abdoulaye_Wade}
\end{table}

\begin{figure}[htb]
	\includegraphics[width=0.9\linewidth]{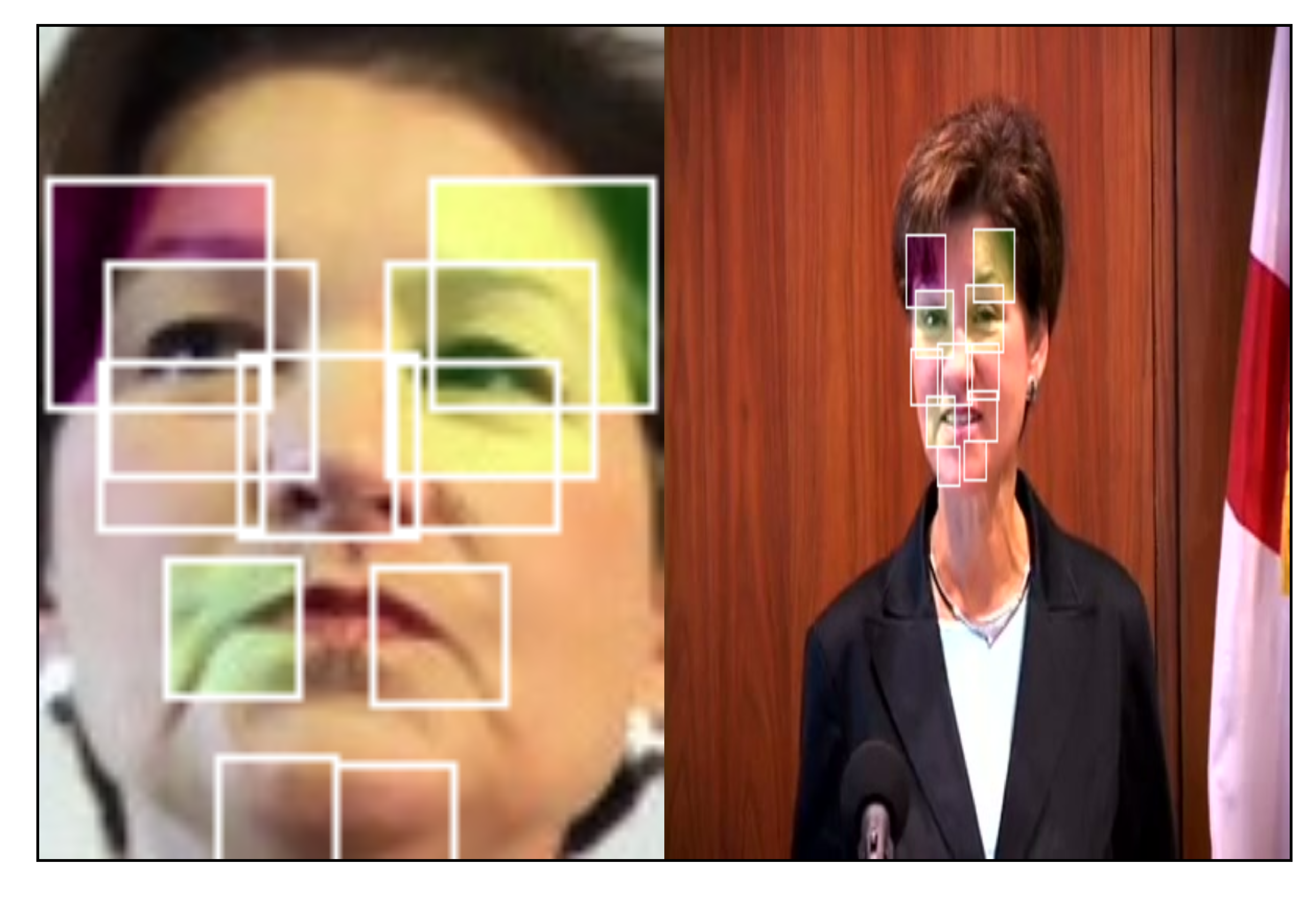}
	\caption{Improved visualization of the single features and dual features' correlation for a matching pair of faces between query images and the corresponding persons' YouTube Faces key-frames.}
	\label{fig:Alex_Sink}
\end{figure}

As a last example we present the explanation shown in Figure~\ref{fig:Alex_Sink}, together with the textual explanations in Table~\ref{tbl:Alex_Sink}. Here 40\% of individual LIBF patch contributions come from inter-patch correlations which makes it difficult to interpret from the textual form, but our visualization clearly reveals the highly voting, correct correspondences for the left lips, right eye and forehead parts while identifying the substantial difference in the left forehead cutout as the most misleading information for the match.

\begin{table}[]  
	\centering
	\begin{tabular}{ccc}
		\toprule
		\textbf{query image feature} & video key-frame patch & contribution \\ \toprule
		foreheadR           &      foreheadR       &   0.283165   \\
		foreheadR           &      foreheadL       &  -0.235641   \\
		lipL             &         lipL         &   0.216977   \\
		foreheadR           &      foreheadR       &   0.214448   \\
		eyeL             &         eyeL         &   0.196984   \\
		eyeR             &         eyeL         &   0.188106   \\
		eyeR             &         eyeR         &   0.174843   \\
		lipL             &         lipL         &   0.174096   \\
		eyeL             &      foreheadL       &  -0.158103   \\
		eyeL             &         eyeR         &   0.144603   \\ \bottomrule
	\end{tabular}
	\caption{Textual form of explanations obtained for the example shown in Figure~\ref{fig:Alex_Sink}.}
	\label{tbl:Alex_Sink}
\end{table}

\section{Conclusion and summary}\label{sec13}
\label{sec:conclusion} 

In this paper, we described a method for face verification in videos, including fully automatic face sample retrieval. 
We have constructed a test dataset based on Youtube Faces. With this dataset and using ArcFace to calculate facial features, we investigated the impact of the quality of the sample data on video verification. It turns out that the method is very robust with regard to face templates that do not show the expected person and when the videos contain more than just the person being searched for. If several people are verified in a video, it is better to set the recognition threshold slightly higher than the optimal value determined when only a single person is searched.

In addition we propose to combine the ArcFace face verification algorithm with an explanation model generating interpretable and transparent explanations of verification decisions. Therefore we use a combination of recently proposed face region descriptors around local, interpretable, meaningful and distinctive face image patches (LIBF) in combination with a recently proposed explainable face verification method based on the explainable boosting machine (EBM). 

In order to show the appropriateness of LIBF features for face verification we performed an extensive set of experiments using a large and generic face database, investigating the performance of the face patch embeddings as a primary building block of our approach. We further performed a large number of experiments regarding the performance of our approach in a video archive documentation use case, showing practically useful verification performance when training EBM using YouTube Faces IJB-B and IJB-C, and applying a fairly strict setting of the matching threshold. Thus the main conclusion drawn from these experiments is that the explainable method is applicable to the video archive use case. The method provides useful interpretations, but applying the method across datasets degrades precision and thus high precision can only be achieved by using a relatively high threshold for matching.
Finally our work makes a novel contribution to communicating explanations to the end user. We performed a detailed statistical analysis of the explanations provided by the numeric feature (combination) importances generated by EBM. We show the different behaviour for different parts of the face (LIBF) in the case of positive and negative verifications. 
In order to communicate this information, we propose to generate color-coded overlays of the LIBF-generated face patches, based on the contributions of the 10 most important individual features. This provides an accessible and intuitive representation, supporting transparency in model decision making, but also facilitating the identification of misleading information, contributing to a more robust and understandable face verification system.

Future work regarding the proposed approach might address the idea of restricting the EBM verification to pairwise face region correlations or the application of proper weights based on the statistical analysis provided in this work. 
Another idea is to combine the ArcFace recognition pipeline with our explanation method. This involves incorporating the tentative verification information from ArcFace to target the explanation. It could be achieved by selecting only good explanation feature dimensions or by focusing more on meaningful binary or even multi-feature dimension correlations. In order to reduce the computational complexity for mobile or embedded devices, the reduction of the LIBF feature dimensionality could be analysed.~
\vspace{1.1cm}

\section*{Declarations}

\subsection*{Data Availability Statement}
All the processed data is based on images and videos from the following datasets:
\begin{itemize}
	\raggedright
	\item NIST IARPA Janus Benchmark-B (IJB-B), \linebreak \url{https://www.nist.gov/programs-projects/face-challenges};
	\item NIST IARPA Janus Benchmark-C (IJB-C), \url{https://www.nist.gov/programs-projects/face-challenges};
	\item YouTube Faces Dataset (YTF)~\cite{Wolf:5995566} (\url{https://www.cs.tau.ac.il/~wolf/ytfaces/}); and
	\item data obtained from DuckDuckGo (\url{https://duckduckgo.com/}).
\end{itemize}
As all the data was obtained from the web at a certain point in time, these data - as well as all processed results - are available to researchers on reasonable request from the authors.

\section*{Acknowledgments}
This work has been partially supported by the Austrian Research Promotion Agency (FFG) under the projects XAIface (European CHIST-ERA program, CHIST-ERA-19-XAI-011) and TailoredMedia (ICT for the Future program). Some parts of the work have been also supported by European Union´s Horizon 2020 research and innovation programme under grant number 951911 - AI4Media.

We would also like to thank Christoph Bauer from the Austrian Broadcasting Corporation (ORF) for providing insights about the practical challenges in archival workflows. 

\bibliographystyle{unsrt}  
\bibliography{bibliography}%
 
\end{document}